\documentclass[11pt]{article}

\usepackage[preprint]{acl}

\usepackage{times}
\usepackage{latexsym}

\usepackage[T1]{fontenc}

\usepackage[utf8]{inputenc}

\usepackage{microtype}

\usepackage{inconsolata}

\usepackage{graphicx}
\usepackage{booktabs}
\usepackage{amsmath}
\usepackage{amssymb}
\usepackage[dvipsnames,table]{xcolor}
\usepackage{enumitem}

\renewcommand{\textfraction}{0.1}
\newcommand{\tablestyle}{\renewcommand{\arraystretch}{1.0}}
\definecolor{groupbg}{gray}{0.91}
\definecolor{oursbg}{HTML}{DDEEF4}
\newcommand{\grouprow}[2]{\rowcolor{groupbg}\multicolumn{#1}{c}{#2}}
\newcommand{\ours}{\rowcolor{oursbg}}
\newcommand{\twoline}[1]{\begin{tabular}[b]{@{}c@{}}#1\end{tabular}}

\newcommand{\pdl}{ProbeDriftLong}
\newcommand{\cawsa}{CAWSA}
\newcommand{\hcawsa}{Hybrid CAWSA}
\newcommand{\sID}{ID}
\newcommand{\sST}{SameTask}
\newcommand{\sLOO}{LOO}
\newcommand{\sDT}{DiffTask}
\newcommand{\sODT}{1D-DiffTask}

\DeclareMathSizes{7.5}{7}{5}{5}
\title{CAWSA: Learning Robust Token-Probability Aggregation\\
for Long-Form LLM Uncertainty}

\author{Gaia Shen\thanks{Work done while at Imperial College London.} \\
  Department of Computing \\
  Imperial College London \\
  \texttt{wgaiashen@gmail.com} \And
  Lihu Chen\footnotemark[1] \\
  Inria Saclay \\
  Palaiseau, France \\
  \texttt{lihu.chen@inria.fr} \And
  Joe Stacey \\
  University of Sheffield \\
  Sheffield, UK \\
  \texttt{j.stacey@sheffield.ac.uk}}

\begin{document}
\begin{NoHyper}\maketitle\end{NoHyper}

\begin{abstract}

Robust uncertainty quantification (UQ) for long-form LLM generations remains challenging, as uncertainty signals are spread across many tokens. Unsupervised methods aggregating token probabilities are effective for short-form generations, but degrade on longer outputs, where no fixed aggregation rule works well across tasks and models. Supervised hidden-state probes perform well in-distribution (ID), but degrade quickly when tested out-of-distribution (OOD). To address this, we propose Constrained Activation-Weighted Surprisal Aggregation (\cawsa{}), an intermediate approach that retains token probabilities as the underlying uncertainty signal, but learns from hidden states how to aggregate them into a robust uncertainty score. We introduce \pdl{} as a comprehensive evaluation framework to test the performance and robustness of \cawsa{}, including under challenging OOD settings that measure generalisation across question answering, summarisation and factual writing tasks. We find that \cawsa{}, which learns only the aggregation weights from labels, outperforms all training-free probability-based baselines across three models, both ID and on mean OOD. Moreover, \cawsa{} can easily be used as the token-probability component of existing hybrid methods, which combine probability-based scores with supervised probes. Combined with a hidden-state probe, it achieves the highest mean OOD performance among the methods we evaluate, improving on the strongest probe baseline by 8\% (PRR 0.308 to 0.333).
\end{abstract}

\section{Introduction}
\label{sec:intro}

\begin{figure*}[t]
  \centering
  \includegraphics[width=\textwidth]{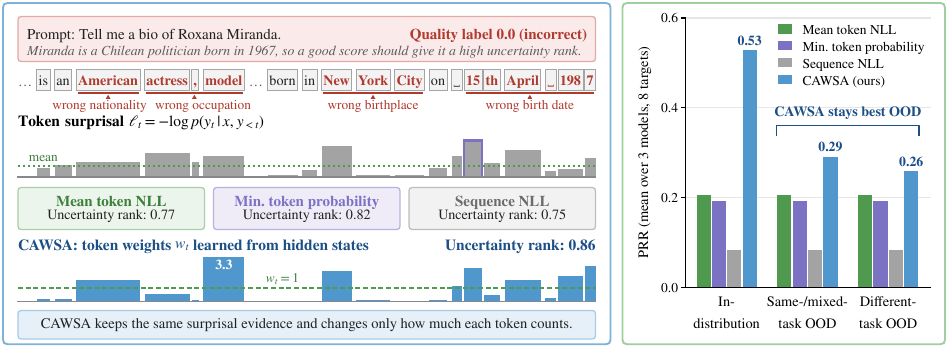}
  \caption{How each rule turns the same token probabilities into one uncertainty score. Left: the start of an incorrect FActScore response from Llama-3.1-8B, with incorrect facts in red. Sequence NLL sums token surprisal, mean token NLL averages it (dotted line) and minimum token probability uses only the most surprising token (purple outline). In this example, \cawsa{} gives greater weight to tokens carrying factual details, such as the birth date and the nationality, and little to tokens such as \textit{is}, \textit{an} and \textit{born}. The uncertainty rank is the share of test responses scored as less uncertain. Right: \cawsa{} achieves a higher PRR than every fixed probability aggregation rule, in-distribution and when trained on other tasks. Same-/mixed-task OOD averages the \sST{} and \sLOO{} settings, and different-task OOD averages \sDT{} and \sODT{}, where all labelled training data come from other task families (Section~\ref{sec:benchmark}).\looseness=-1 }
  \label{fig:cawsa}
\end{figure*}

Uncertainty quantification (UQ) methods seek to assign a score to each large language model (LLM) output that indicates how reliable it is.
Such scores allow a system to abstain from answering or to pass an output to human review when uncertainty is high \citep{kamath-etal-2020-selective,huang-etal-2025-confidence,vashurin-etal-2025-benchmarking}.
Assigning a reliable score is especially difficult for long-form generation, where a response can span tens to hundreds of tokens and uncertainty may be distributed across many positions. What makes a response unreliable also differs across tasks, so methods developed on one long-form task may not generalise to another.

One widely used signal is the probability of each generated token, which requires no labelled training data but must be aggregated into a single response-level score.
Common rules make conflicting assumptions about where uncertainty lies, such as averaging surprisal over all tokens or letting the least probable token decide  \citep{fomicheva-etal-2020-unsupervised,vashurin-etal-2025-benchmarking}.
We find that no such fixed aggregation rule is reliable across long-form tasks and models. On the other hand, hidden states provide a different signal.
Probes trained on them perform strongly in-distribution \citep{azaria-mitchell-2023-internal,kossen2024semantic,orgad2025llms,shelmanov-etal-2025-head}, but what they learn can depend strongly on the labelled training data, and their performance falls when training and evaluation tasks differ \citep{orgad2025llms,stacey2026robust}.
This creates a tension.
Long-form aggregation should adapt to the response, but learning that adaptation too freely from labelled data risks reproducing the source dependence of direct probes.\looseness=-1

To address this tension, we propose Constrained Activation-Weighted Surprisal Aggregation (\cawsa{}), which combines the two signals at the level of individual tokens (Figure~\ref{fig:cawsa}).
\cawsa{} retains token surprisal as the uncertainty evidence and uses hidden states only to learn how strongly each position should contribute to the response score. Unlike prior methods, which weight token probabilities using fixed heuristics or separate models \citep{duan-etal-2024-shifting,lin-etal-2024-contextualized,bakman-etal-2024-mars,yaldiz-etal-2025-design}, \cawsa{} learns these weights from the generating model's own hidden states.
The learned weights are constrained towards uniform averaging, limiting how far supervision from one task can reshape the underlying probability score.
Because \cawsa{} remains a token-probability score, it can also replace the fixed probability component of existing hybrid methods, which combine probability-based scores with supervised probes.

To test whether this learned aggregation generalises beyond its training task, we introduce \pdl{}, a new benchmark of long-form datasets from three task families: question answering, summarisation and factual writing.
\pdl{} moves the labelled training data from the target dataset to different long-form tasks while keeping the evaluated responses and quality labels fixed, enabling controlled in-distribution (ID) and out-of-distribution (OOD) comparisons.

To summarise our contributions:
\begin{enumerate}[leftmargin=*,itemsep=2pt,topsep=3pt]
  \item We propose \cawsa{}, a constrained learned aggregation of token probabilities that outperforms the other probability-based methods we evaluate both in- and out-of-distribution.
  \item We introduce \pdl{}, a controlled benchmark to extensively test the generalisation of our methods and those proposed in prior work. We release it as a Python library\footnote{Available at \href{https://github.com/wgaiashen/ProbeDriftLong}{\nolinkurl{github.com/wgaiashen/ProbeDriftLong}}.}, so that future UQ methods can be evaluated under the same controlled task shift.
  \item We show that \cawsa{} strengthens hybrid UQ methods. It improves Hybrid Back-Off \citep{stacey2026robust} in every setting, and \hcawsa{}, which combines it with SAPLMA \citep{azaria-mitchell-2023-internal}, achieves the strongest average OOD performance in our evaluation.
\end{enumerate}

\section{Related Work}
\label{sec:related}

\paragraph{Long-Form UQ.}
Long-form UQ methods draw on several sources of uncertainty evidence.
Sampling-based methods measure consistency across several generations for the same prompt \citep{kuhn2023semantic,manakul-etal-2023-selfcheckgpt,farquhar2024detecting,zhang-etal-2024-luq,bouchard2026finegrained,fan-etal-2026-iuq}, which can increase inference cost.
Supervised methods instead learn uncertainty estimates from model internals such as hidden states and attention \citep{azaria-mitchell-2023-internal,orgad2025llms,shelmanov-etal-2025-head,obeso2025realtime}. They perform strongly in-distribution but their dependence on labelled training data can limit OOD generalisation \citep{orgad2025llms,stacey2026robust}.
Token-probability methods are commonly used, either on their own because they can score a response without labelled training data \citep{fomicheva-etal-2020-unsupervised,fadeeva-etal-2024-fact,vashurin-etal-2025-benchmarking}, or combined with supervised estimates in existing methods \citep{vazhentsev-etal-2025-token,stacey2026robust}.
However, their effectiveness depends on how uncertainty is aggregated across the generated tokens (Section~\ref{sec:ana-fixed}).
We therefore investigate whether the hidden states that make supervised methods strong ID can guide this token-probability aggregation.

\paragraph{Aggregating Token Probabilities.}
Token probabilities provide an uncertainty signal at every generated position without requiring labelled training data.
Common aggregation rules sum or average token surprisal, or use the least probable token \citep{fomicheva-etal-2020-unsupervised,vashurin-etal-2025-benchmarking}.
Other methods modify token-level probability scores using semantic relevance, the meaning of alternative next tokens \citep{frost2026stepwise}, model attention or recurrent combinations of attention and confidence \citep{duan-etal-2024-shifting,lin-etal-2024-contextualized,vazhentsev2025attention}. Learned scoring functions instead weight or combine token probabilities using a separate encoder that reads the response text, trained on short-answer tasks \citep{bakman-etal-2024-mars,yaldiz-etal-2025-design}.
Supervised approaches can also learn corrected token-level confidence estimates from response-quality labels \citep{vazhentsev2025unconditional}.
\cawsa{} differs by leaving token surprisal unchanged and learning from the generating model's own hidden states only how to weight each token's contribution to the response score. As not all tokens are equally informative about response quality, these weights let \cawsa{} identify, within each response, which token probabilities should drive its uncertainty score, rather than fixing this in advance.

\paragraph{Hidden-State Probes and Hybrid Methods.}
Hidden states contain signals associated with generation correctness, motivating learned probes and analyses of where these signals occur within a response \citep{azaria-mitchell-2023-internal,kossen2024semantic,orgad2025llms}. Attention-pooling probes also learn token weights from hidden states, but use them to pool the hidden states themselves into a direct prediction \citep{kantamneni2025sparse,mckenzie2025detecting}.
Beyond hidden states, probes can also use attention features or distances between internal representations and the training data, often together with token probabilities \citep{chuang-etal-2024-lookback,shelmanov-etal-2025-head,vazhentsev-etal-2025-token}.
Several state-of-the-art methods achieve their best performance by combining such a supervised estimate with a separate token-probability score, also referred to as \emph{hybrid methods} \citep{vazhentsev-etal-2023-hybrid,vazhentsev-etal-2025-token,stacey2026robust}.
These methods motivate combining probability and internal representations, but only do so after aggregation.
\cawsa{} instead combines them while the response score is being formed, and can also serve as the probability component of these hybrids.

\paragraph{Evaluating Robustness in Long-Form Generation.}
What makes a long-form response unreliable depends on the task.
A biography can mix supported and fabricated facts \citep{min-etal-2023-factscore}, a summary can be fluent but unfaithful to its source \citep{maynez-etal-2020-faithfulness}, and an answer to an ambiguous question can be incomplete if it addresses only one possible interpretation \citep{stelmakh-etal-2022-asqa}.
However, long-form UQ methods are commonly developed and evaluated within a single task family, often factual writing about entities such as biographies \citep{zhang-etal-2024-luq,farquhar2024detecting,fadeeva-etal-2024-fact,bouchard2026finegrained,fan-etal-2026-iuq,shelmanov-etal-2025-head}.
Studies examining the transfer of supervised methods report mixed findings.
Some report generalisation to new domains, languages, tasks or models \citep{chuang-etal-2024-lookback,shelmanov-etal-2025-head,obeso2025realtime}, whereas others find performance around or below random ranking when trained on different datasets \citep{vazhentsev2025attention,stacey2026robust}.
These findings are difficult to compare because studies differ in their definitions of distribution shift, scoring units and evaluation setups \citep{stacey2026robust}.
Existing UQ benchmarks either train supervised methods only on the target dataset \citep{vashurin-etal-2025-benchmarking} or cover few long-form tasks \citep{muller2026benchmarking,stacey2026robust}.
\pdl{} addresses this gap by varying labelled training data across eight long-form datasets from three task families while keeping evaluation fixed and mapping quality labels onto a common graded scale (Section~\ref{sec:benchmark}).

\section{Constrained Activation-Weighted Surprisal Aggregation}
\label{sec:cawsa}

We introduce Constrained Activation-Weighted Surprisal Aggregation (\cawsa{}), an intermediate approach between training-free probability-based methods and supervised hidden-state probes.
\cawsa{} keeps token surprisal as the uncertainty signal while using hidden states to learn how strongly each token contributes to the response score (Figure~\ref{fig:cawsa}).

\paragraph{Activation-Weighted Surprisal.}
Let $\ell_t=-\log p(y_t\mid x,y_{<t})$ be the surprisal of generated token $t$, and let $h_t$ be its middle-layer hidden state.
A small MLP $g_\phi$ maps each $h_t$ to a scalar $r_t$.
Over the $n$ response tokens, excluding special tokens, we use a softmax to turn these scores into positive weights that sum to $n$:
\begin{equation}
  \begin{aligned}
    w_t &= n\,\frac{\exp(r_t)}{\sum_{j=1}^{n}\exp(r_j)}, \\
    U_{\mathrm{CAWSA}} &= \frac{1}{n}\sum_{t=1}^{n} w_t\,\ell_t .
  \end{aligned}
  \label{eq:score}
\end{equation}
\cawsa{} therefore changes how token probabilities are combined without replacing them with a separate learned uncertainty score.
When all $w_t=1$, it reduces exactly to mean token NLL over the same tokens.
More generally, with $\mu=\frac{1}{n}\sum_{t}\ell_t$ the mean token NLL of the response, the score decomposes as
\begin{equation}
  U_{\mathrm{CAWSA}} = \mu + \underbrace{\tfrac{1}{n}\textstyle\sum_{t}(w_t-1)(\ell_t-\mu)}_{C} ,
  \label{eq:decomp}
\end{equation}
so \cawsa{} is mean token NLL plus a correction $C$ determined by the learned weights.

\paragraph{Constrained Training.}
\cawsa{} is trained to rank lower-quality responses as more uncertain, using quality labels $q_i\in[0,1]$ from an LLM judge (Section~\ref{sec:benchmark}).
Within each minibatch $B$, the soft rank of response $i$ is
\begin{equation}
  \hat{R}_i = 1 + \sum_{\substack{j\in B\\ j\neq i}}
    \sigma\!\left(
      \frac{U_{\mathrm{CAWSA}}^{(i)}-U_{\mathrm{CAWSA}}^{(j)}}{\tau}
    \right),
  \label{eq:softrank-main}
\end{equation}
where $U_{\mathrm{CAWSA}}^{(i)}$ is the \cawsa{} score of response $i$, $\sigma$ is the logistic function and $\tau=1$.
The target rank $R_i$ is the rank of $1-q_i$ within the minibatch, so lower-quality responses should receive higher uncertainty.

A flexible weighting network may still learn patterns that fit the labelled source data but do not transfer to a different task.
We therefore penalise deviations of the token weights from uniform averaging.
For response $i$ with $G_i$ generated tokens, the penalty is
\begin{equation}
  \Omega_i = \frac{1}{G_i}\sum_{t=1}^{G_i}(w_{it}-1)^2 .
  \label{eq:shrink-main}
\end{equation}
We minimise
\begin{equation}
  \mathcal{L} = \frac{1}{|B|}\sum_{i\in B}
     \big(R_i-\hat{R}_i\big)^2
     + \lambda\,\frac{1}{|B|}\sum_{i\in B}\Omega_i .
  \label{eq:loss-main}
\end{equation}
The first term aligns training with the ranking evaluated by PRR (Section~\ref{sec:benchmark}), while the second limits movement away from uniform aggregation.
We use $\lambda=2$ throughout, while $\lambda=0$ removes the penalty and gives an otherwise identical unconstrained variant (Section~\ref{sec:ana-constraint}).
Only $g_\phi$ is trained, and the LLM stays frozen.
The weighting network has hidden layers of sizes 256, 128 and 64 with ReLU activations.
At test time, \cawsa{} adds only one forward pass of $g_\phi$ over hidden states already produced during generation.
Further optimisation and token-filtering details are in Appendix~\ref{app:cawsa}.

\paragraph{\cawsa{} in Hybrid Methods.}
Because \cawsa{} produces a token-probability score, it can replace the probability component of existing hybrid methods that also use supervised estimates.
We consider two integrations.
\cawsa{}-HBO replaces sequence NLL with \cawsa{} in Hybrid Back-Off (HBO) \citep{stacey2026robust}, retaining its distance-based reduction of the SAPLMA contribution under distribution shift.
We also propose \hcawsa{}, a simple hybrid that averages \cawsa{} and SAPLMA with equal weight, so that no weight is fitted to the source task.
As the two scores lie on different scales, each is first converted to its percentile among held-out source responses, following HUQ \citep{vazhentsev-etal-2023-hybrid,vazhentsev-etal-2025-token}. This enables every response to be scored independently (Appendix~\ref{app:combinations}).

\section{Experimental Setup}
\label{sec:benchmark}

\paragraph{\pdl{}.}
We introduce \pdl{}, a novel framework for evaluating the robustness of response-level UQ methods on long-form generations.
Building on \citeauthor{stacey2026robust}'s \citeyearpar{stacey2026robust} ProbeDrift controlled-transfer design, \pdl{} evaluates UQ methods across five training settings.
As in ProbeDrift, the training budget is held constant, while the sources of training data become progressively less similar to the target dataset.
In particular, for each target long-form dataset, we test supervised methods after training on 1) the training split of the target dataset, which provides the in-distribution setting (\textit{\sID{}}), 2) other datasets from the same task family (\textit{\sST{}}), 3) all seven other datasets from both the same and different task families (leave-one-out, or \textit{\sLOO{}}), 4) datasets from only the other task families (\textit{\sDT{}}), and 5) a single dataset from a different task family (\textit{\sODT{}}).
Together, these settings test transfer across the three long-form task families described next.

\paragraph{Datasets and Models.}
To test whether our findings hold beyond a single domain, \pdl{} includes eight datasets from three task families, covering question answering, summarisation and factual writing.
For question answering, we use biomedical research questions from PubMedQA \citep{jin-etal-2019-pubmedqa}, consumer health questions from MedQuAD \citep{benabacha2019question}, and ambiguous factoid questions from ASQA \citep{stelmakh-etal-2022-asqa}.
For summarisation, we use news articles from XSum \citep{narayan-etal-2018-dont} and CNN/DailyMail \citep{hermann2015teaching,nallapati-etal-2016-abstractive}, and written dialogues from SAMSum \citep{gliwa-etal-2019-samsum}.
For factual writing, we use expert-curated questions from ExpertQA \citep{malaviya-etal-2024-expertqa} and biography prompts from FActScore \citep{min-etal-2023-factscore}.
These groups determine which datasets count as same-task and different-task training sources.
We generate one response per prompt with greedy decoding from Llama-3.1-8B \citep{grattafiori2024llama3}, Qwen2.5-14B \citep{qwen2025qwen25} and Gemma-2-9B \citep{gemma2024gemma2}.
Further dataset, training-pool and generation details are given in Appendix~\ref{app:benchmark}.\looseness=-1

\paragraph{Response Quality.}
A good response means different things across the three task families.
Therefore, we use an LLM judge whose inputs and instructions depend on the task family, and map its judgements onto a common graded scale from 0 to 1, where higher values indicate better responses.
The same quality scores are used as training targets for supervised methods and to evaluate all methods.
Appendix~\ref{app:labels} describes the judge.
As LLM judges can have systematic biases \citep{gera-etal-2025-justrank}, we also validate the labels against human preferences and repeat the evaluation with a second judge from a different model family (Appendix~\ref{app:full}).

\paragraph{Baselines.}
We compare our \cawsa{} method against several families of response-level UQ methods.
Training-free probability baselines include \textit{sequence NLL} \citep{vashurin-etal-2025-benchmarking}, \textit{mean token NLL} \citep{fomicheva-etal-2020-unsupervised,vashurin-etal-2025-benchmarking}, \textit{minimum token probability}, and relevance-weighted \textit{TokenSAR} \citep{duan-etal-2024-shifting}.
We also include two claim-localised scores inspired by the answer-localisation analysis of \citet{orgad2025llms}, which average or sum token NLL over the claim-bearing spans extracted by an LLM from each response (respectively, \textit{claim-span mean NLL} and \textit{claim-span sequence NLL}).
Supervised baselines include SAPLMA \citep{azaria-mitchell-2023-internal,stacey2026robust}, a learned attention-pooling probe \citep{kantamneni2025sparse,mckenzie2025detecting}, a response-level adaptation of Lookback Lens \citep{chuang-etal-2024-lookback}, and the SATMD and SATRMD density estimators \citep{vazhentsev-etal-2025-token}.
Finally, we evaluate hybrid methods that combine supervised and probability-based uncertainty signals, namely HBO \citep{stacey2026robust}, the HUQ hybrids of SATMD and SATRMD \citep{vazhentsev-etal-2023-hybrid,vazhentsev-etal-2025-token}, and SATMD-MSP and SATRMD-MSP, which add maximum sequence probability (MSP), in the form of sequence NLL, and mean token entropy as input features of the density estimators \citep{vazhentsev-etal-2025-token,stacey2026robust}.
Full method definitions and implementation details are given in Appendix~\ref{app:baselines}.

\begin{table*}[t]
  \centering
  \fontsize{7.5}{8.8}\selectfont\tablestyle
  \setlength{\tabcolsep}{2.3pt}
  \begin{tabular}{lccccccccccccccc}
    \toprule
    & \multicolumn{5}{c}{Llama-3.1-8B} & \multicolumn{5}{c}{Qwen2.5-14B} & \multicolumn{5}{c}{Gemma-2-9B} \\
    \cmidrule(lr){2-6}\cmidrule(lr){7-11}\cmidrule(lr){12-16}
    Method & \sID{} & \twoline{Same-\\Task} & \sLOO{} & \twoline{Diff-\\Task} & \twoline{1D-Diff-\\Task} & \sID{} & \twoline{Same-\\Task} & \sLOO{} & \twoline{Diff-\\Task} & \twoline{1D-Diff-\\Task} & \sID{} & \twoline{Same-\\Task} & \sLOO{} & \twoline{Diff-\\Task} & \twoline{1D-Diff-\\Task} \\
    \midrule
    \grouprow{16}{Training-free probability aggregation} \\
    Sequence NLL & 0.093 & 0.093 & 0.093 & 0.093 & 0.093 & $-$0.028 & $-$0.028 & $-$0.028 & $-$0.028 & $-$0.028 & 0.183 & 0.183 & 0.183 & 0.183 & 0.183 \\
    Mean token NLL & 0.244 & 0.244 & 0.244 & 0.244 & 0.244 & 0.205 & 0.205 & 0.205 & 0.205 & 0.205 & 0.166 & 0.166 & 0.166 & 0.166 & 0.166 \\
    Min.\ token prob. & 0.220 & 0.220 & 0.220 & 0.220 & 0.220 & 0.146 & 0.146 & 0.146 & 0.146 & 0.146 & 0.210 & 0.210 & 0.210 & 0.210 & 0.210 \\
    TokenSAR & 0.244 & 0.244 & 0.244 & 0.244 & 0.244 & 0.206 & 0.206 & 0.206 & 0.206 & 0.206 & 0.160 & 0.160 & 0.160 & 0.160 & 0.160 \\
    Claim-span mean NLL & 0.202 & 0.202 & 0.202 & 0.202 & 0.202 & 0.241 & 0.241 & 0.241 & 0.241 & 0.241 & 0.143 & 0.143 & 0.143 & 0.143 & 0.143 \\
    Claim-span seq.\ NLL & 0.111 & 0.111 & 0.111 & 0.111 & 0.111 & 0.116 & 0.116 & 0.116 & 0.116 & 0.116 & 0.198 & 0.198 & 0.198 & 0.198 & 0.198 \\
    \grouprow{16}{Learned probability aggregation (ours)} \\
    \ours \cawsa{} & \textbf{0.556} & \textbf{0.347} & \textbf{0.357} & \textbf{0.311} & \textbf{0.296} & \textbf{0.496} & \textbf{0.250} & \textbf{0.264} & 0.236 & \textbf{0.267} & \textbf{0.534} & \textbf{0.261} & \textbf{0.270} & \textbf{0.249} & 0.193 \\
    \bottomrule
  \end{tabular}
  \caption{PRR of token-probability methods per base model, averaged over eight targets and, for \cawsa{} (tinted), three seeds. Training-free methods use no labelled data, so one value applies to every setting. Bold marks \cawsa{} values above every training-free method for that model (all except \sDT{} on Qwen2.5-14B and \sODT{} on Gemma-2-9B).}
  \label{tab:probability}
\end{table*}

\paragraph{Metrics.}
We use the Prediction-Rejection Ratio (PRR) \citep{malinin-etal-2017-incorporating,vashurin-etal-2025-benchmarking}, which allows us to evaluate uncertainty directly against graded response-quality scores rather than thresholding them into binary labels.
A useful uncertainty score should reject low-quality responses first, so that the mean quality of the retained responses rises as more are rejected.
PRR compares the area under the resulting rejection curve with those of random and oracle rankings, $\mathrm{PRR} = (A_{\mathrm{UQ}} - A_{\mathrm{random}})/(A_{\mathrm{oracle}} - A_{\mathrm{random}})$, where $A_{\mathrm{UQ}}$, $A_{\mathrm{random}}$ and $A_{\mathrm{oracle}}$ are the areas for the uncertainty, random and oracle rankings.
PRR is 0 for random ranking and 1 for oracle ranking, while negative values indicate worse-than-random rejection.
We compare methods with a paired bootstrap over the eight target datasets (Appendix~\ref{app:averaging}).

\section{Results}
\label{sec:probability}

\subsection{\cawsa{} Outperforms Training-Free Aggregation Both In-Distribution and Out-of-Distribution}
\label{sec:res-probability}
\label{sec:ana-fixed}

\cawsa{} outperforms all training-free probability-based baselines on every model, both in-distribution and on mean OOD (Tables~\ref{tab:probability} and~\ref{tab:hybrids}, and Appendix Table~\ref{tab:qwen-avg}).
As expected, the advantage is larger in-distribution, where \cawsa{} outperforms both minimum token probability and mean token NLL on all 24 model--dataset pairs (Appendix Table~\ref{tab:fixed-rules}).
Notably, this advantage persists out of distribution (Appendix Table~\ref{tab:paired}).
The same conclusions hold when methods are compared with AUROC instead of PRR (Appendix Table~\ref{tab:auroc}).

\begin{figure}[t]
  \centering
  \includegraphics[width=0.9\columnwidth]{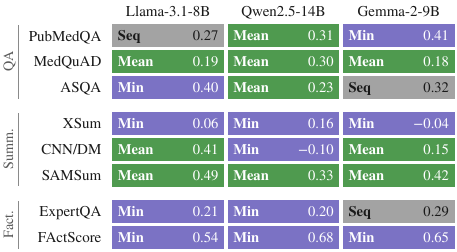}
  \caption{No fixed probability aggregation rule is consistently best across long-form tasks and models. Each cell names the rule with the highest PRR for that model and target dataset (Mean = mean token NLL; Min = minimum token probability; Seq = sequence NLL) and gives its PRR, where negative values are worse than random.\looseness=-1 }
  \label{fig:fixed-rules}
\end{figure}

Among the training-free baselines, mean token NLL is the strongest on average, and sequence NLL and its claim-span variant are the weakest.
Weighting tokens by their semantic relevance, as TokenSAR does \citep{duan-etal-2024-shifting}, performs close to mean token NLL, and restricting the score to claim spans does not reliably improve on using all response tokens.
Moreover, no fixed rule is consistently best across individual models and datasets (Figure~\ref{fig:fixed-rules}).
Minimum token probability and mean token NLL each perform best in many cases, while sequence NLL is preferred elsewhere, and in some cases even the strongest of the three performs worse than random.
The choice matters, as the median gap between the best and worst rule is 0.23 PRR (Appendix Table~\ref{tab:fixed-rules}).
Different long-form datasets therefore need different aggregation, which a fixed rule cannot provide but \cawsa{} learns from the data.

\begin{figure*}[t]
  \centering
  \includegraphics[width=\textwidth]{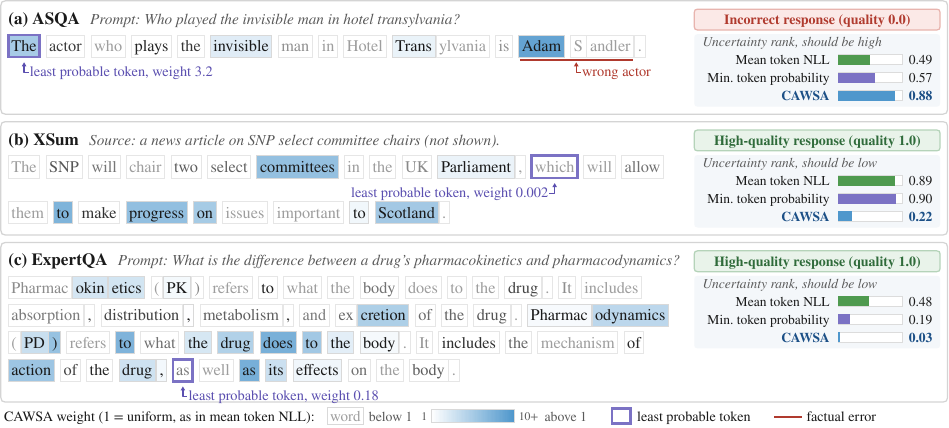}
  \caption{Examples of the token weights learned by \cawsa{} on three test responses from Llama-3.1-8B, in-distribution, one from each task family. Blue shading shows weights above one and faded text shows weights below one, both on a log scale, where a weight of one corresponds to uniform aggregation, as in mean token NLL. Purple outlines mark the least probable token, which alone sets minimum token probability, and red lines mark factual errors, identified by comparison with the reference answer. The panel on the right of each example gives its quality label and its uncertainty rank under each method, as in Figure~\ref{fig:cawsa}, where a higher rank means more uncertain. In the incorrect ASQA response, \cawsa{} gives the highest weight to the wrong name given for the actor, and ranks the response as more uncertain than both fixed rules do. In the high-quality XSum and ExpertQA responses, it gives little weight to a surprising linking word, and ranks both responses as less uncertain than both fixed rules do. Weights are averaged over three training seeds.}
  \label{fig:examples}
\vspace{-2pt}
\end{figure*}

\subsection{What \cawsa{} Learns}
\label{sec:ana-learn}

A token can be surprising because the model is unsure of the content it states, or only because the same content could be phrased or formatted in several ways \citep{kuhn2023semantic,duan-etal-2024-shifting}.
Only the first kind bears on whether the response is correct, but token probabilities alone cannot separate the two.
\cawsa{} instead learns from the hidden state how much the surprisal of each token says about the quality of the response (Figure~\ref{fig:examples}).
In an incorrect ASQA answer (a), for example, its largest weight falls on the wrong name given for the actor, and it ranks the response as more uncertain than both fixed rules do.
In high-quality XSum and ExpertQA responses (b and c), it gives little weight to a linking word that alone sets minimum token probability, and ranks both responses as less uncertain than both fixed rules do.
In this way, \cawsa{} uses hidden states to redistribute probability evidence rather than to replace it with a direct prediction.
This narrower role may explain why, under different-task OOD, it loses a smaller share of its in-distribution performance than direct probes (Appendix Table~\ref{tab:qwen-avg}).
A probe learns from the source task how hidden states relate to quality, whereas \cawsa{} only learns which surprisal values to emphasise.

\subsection{The Constraint Keeps \cawsa{} Anchored to Token Probabilities}
\label{sec:ana-constraint}

As shown by the decomposition in Equation~\ref{eq:decomp}, \cawsa{} can be viewed as mean token NLL plus a correction determined by the learned weights. The constraint penalises large departures of the weights from uniform, limiting how far the learned correction can move the score from its probability anchor.
In practice, it reduces the size of the correction relative to mean token NLL by about 40\% and raises the rank correlation between the two scores from 0.39 to 0.68 (Appendix Table~\ref{tab:correction}).
This probability anchoring matters under distribution shift, because a correction learned on one task may point in the wrong direction on another.
Removing the constraint, with everything else unchanged, weakens \cawsa{} in every setting on each base model, and its mean OOD PRR, averaged over models, falls below that of mean token NLL over the same tokens (Appendix Tables~\ref{tab:lambda} and~\ref{tab:paired}). The benefit therefore comes from constrained learned aggregation rather than simply adding a flexible hidden-state weighting network.

\begin{table*}[t]
  \centering
  \fontsize{7.5}{8.8}\selectfont\tablestyle
  \setlength{\tabcolsep}{2.8pt}
  \begin{tabular}{lcccccccccccc}
    \toprule
    & \multicolumn{6}{c}{Llama-3.1-8B} & \multicolumn{6}{c}{Gemma-2-9B} \\
    \cmidrule(lr){2-7}\cmidrule(lr){8-13}
    Method & \sID{} & \twoline{Same-\\Task} & \sLOO{} & \twoline{Diff-\\Task} & \twoline{1D-Diff-\\Task} & \twoline{Mean\\OOD} & \sID{} & \twoline{Same-\\Task} & \sLOO{} & \twoline{Diff-\\Task} & \twoline{1D-Diff-\\Task} & \twoline{Mean\\OOD} \\
    \midrule
    \grouprow{13}{Learned probability aggregation (ours)} \\
    \ours \cawsa{} & 0.556 & 0.347 & 0.357 & 0.311 & 0.296 & 0.328 & 0.534 & 0.261 & 0.270 & 0.249 & 0.193 & 0.243 \\
    \grouprow{13}{Hidden-state probes} \\
    Attention pooling & \textbf{0.626} & 0.344 & 0.356 & 0.265 & 0.246 & 0.303 & 0.533 & 0.256 & 0.282 & 0.234 & 0.176 & 0.237 \\
    Lookback Lens & 0.526 & 0.232 & 0.277 & 0.193 & 0.119 & 0.205 & 0.561 & 0.218 & 0.218 & 0.166 & 0.037 & 0.160 \\
    SAPLMA & 0.613 & 0.342 & 0.371 & 0.297 & 0.267 & 0.319 & \textbf{0.604} & \textbf{0.366} & \textbf{0.363} & 0.304 & 0.243 & 0.319 \\
    \grouprow{13}{Cross-layer density} \\
    SATMD & 0.315 & $-$0.009 & $-$0.012 & 0.039 & 0.072 & 0.023 & 0.362 & 0.064 & 0.051 & 0.117 & $-$0.011 & 0.055 \\
    SATRMD & 0.306 & 0.037 & 0.017 & $-$0.047 & 0.013 & 0.005 & 0.322 & 0.008 & 0.113 & 0.124 & $-$0.039 & 0.051 \\
    \grouprow{13}{Existing hybrid methods} \\
    HUQ-SATMD & 0.334 & 0.029 & $-$0.001 & 0.035 & 0.071 & 0.033 & 0.379 & 0.119 & 0.092 & 0.126 & 0.031 & 0.092 \\
    HUQ-SATRMD & 0.329 & 0.087 & 0.024 & $-$0.048 & 0.028 & 0.023 & 0.336 & 0.146 & 0.143 & 0.125 & 0.018 & 0.108 \\
    SATMD-MSP & 0.415 & 0.157 & 0.138 & 0.165 & 0.054 & 0.128 & 0.398 & 0.152 & 0.118 & 0.207 & $-$0.042 & 0.109 \\
    SATRMD-MSP & 0.418 & 0.176 & 0.173 & 0.088 & 0.067 & 0.126 & 0.395 & 0.114 & 0.249 & 0.239 & $-$0.083 & 0.130 \\
    HBO & 0.254 & 0.125 & 0.124 & 0.094 & 0.093 & 0.109 & 0.307 & 0.187 & 0.196 & 0.183 & 0.183 & 0.187 \\
    \grouprow{13}{Hybrid methods with \cawsa{} (ours)} \\
    \ours \cawsa{}-HBO & 0.582 & 0.353 & 0.364 & 0.311 & 0.296 & 0.331 & 0.564 & 0.264 & 0.280 & 0.249 & 0.193 & 0.247 \\
    \ours \hcawsa{} & 0.613 & \textbf{0.384} & \textbf{0.410} & \textbf{0.333} & \textbf{0.344} & \textbf{0.368} & 0.598 & 0.359 & 0.360 & \textbf{0.324} & \textbf{0.245} & \textbf{0.322} \\
    \bottomrule
  \end{tabular}
  \caption{PRR on Llama-3.1-8B and Gemma-2-9B, averaged over eight targets and, for seeded methods, three seeds. Mean OOD averages the four OOD settings. Tinted rows are methods proposed in this paper. Appendix Table~\ref{tab:qwen-avg} adds Qwen2.5-14B and the three-model average. Bold marks the best score in each column.}
  \label{tab:hybrids}
\vspace{-4pt}
\end{table*}

\subsection{\cawsa{} Improves Hybrid Methods}
\label{sec:res-hybrid}
\label{sec:res-strongest}
\label{sec:res-existing}
Combining \cawsa{} with a hidden-state probe achieves the highest mean OOD performance on \pdl{} among the methods we evaluate (Table~\ref{tab:hybrids}).
On each of the three base models, our simple \hcawsa{} achieves the highest mean OOD PRR of all the probability-based, hidden-state and hybrid methods we evaluate (Tables~\ref{tab:probability} and~\ref{tab:hybrids}, and Appendix Table~\ref{tab:qwen-avg}).
Averaged over the models, its mean OOD PRR of 0.333 is 8\% higher than that of SAPLMA, the strongest hidden-state probe on average, and more than three times that of HBO and more than twice that of any density-based hybrid.
It also has the highest average in every OOD setting, and its improvement over SAPLMA is largest under different-task OOD, reaching 15\% in \sODT{}.
Averaged over the OOD settings, \hcawsa{} improves on \cawsa{} alone on all eight target datasets and on SAPLMA on five (Appendix~\ref{app:combinations}, with bootstrap intervals in Appendix Table~\ref{tab:paired}).

\cawsa{} can also improve an existing hybrid method by replacing its probability component.
Using \cawsa{} in place of sequence NLL in HBO (\cawsa{}-HBO) improves it in every setting and more than doubles its mean OOD PRR averaged over the three models (Table~\ref{tab:hybrids} and Appendix Table~\ref{tab:qwen-avg}).
By contrast, the HUQ hybrids of SATMD and SATRMD, which combine the density estimators with sequence probability, lose most of their in-distribution performance OOD, and even SATMD-MSP and SATRMD-MSP, the strongest density-based methods, fall below minimum token probability on average out of distribution (Tables~\ref{tab:probability} and~\ref{tab:hybrids}, and Appendix Table~\ref{tab:qwen-avg}).

\subsection{\cawsa{} Complements Hidden-State Probes}
\label{sec:res-probes}
\label{sec:ana-complement}
Hidden-state probes remain strong baselines on \pdl{}, and in line with \citet{stacey2026robust}, SAPLMA is the strongest probe on average, both in-distribution and out of distribution (Table~\ref{tab:hybrids} and Appendix Table~\ref{tab:qwen-avg}).
Token probabilities nevertheless provide complementary information that these probes do not fully capture, especially under different-task OOD, where hidden-state probes perform worst (Section~\ref{sec:res-hybrid}).
\cawsa{} in particular captures more of this signal than fixed aggregation rules do (Section~\ref{sec:res-probability}).
To test whether the improvement of \hcawsa{} over SAPLMA simply comes from averaging two learned predictors, we combine SAPLMA in the same way with a second hidden-state method, the attention-pooling probe.
Unlike \hcawsa{}, this combination does not improve the mean OOD PRR of SAPLMA (Appendix Table~\ref{tab:paired}).
This is because SAPLMA and attention pooling both predict response quality directly from hidden states, whereas \cawsa{} uses hidden states to determine how token surprisal should contribute to the response-level score.
Consistent with this, \cawsa{} agrees with SAPLMA less than the attention-pooling probe does in 113 of the 120 combinations of model, target and setting, especially under different-task OOD (Appendix~\ref{app:agreement}). Therefore, \cawsa{} and SAPLMA retain complementary information under distribution shift, which a second hidden-state probe does not provide.

\section{Discussion and Conclusion}
\label{sec:conclusion}

Our results on \pdl{} suggest that robustness in long-form UQ is not a property of the uncertainty signal alone.
It also depends on how that signal is converted into a response-level score and how strongly this conversion depends on the labelled source distribution.
Methods that are strongest when supervision matches the target need not retain that advantage after the task changes, while training-free probability scores avoid this source dependence but remain sensitive to how token-level evidence is aggregated.

{\spaceskip=.24em plus .15em minus .10em\relax These findings have three implications for how long-form UQ methods are built and evaluated.
First, token probabilities appear to contain more useful long-form uncertainty information than fixed aggregation rules expose.
\cawsa{} improves their use by learning how probability evidence should be combined while constraining that adaptation towards uniform averaging, and this remains beneficial when labelled data come from a different task family.
Second, hidden states and token probabilities need not be treated as alternative uncertainty signals.
As \hcawsa{} shows, hidden states can both guide how probability evidence is aggregated and add complementary information.
Because many state-of-the-art UQ methods already use token probabilities, better aggregation can also improve them directly, as demonstrated with HBO.
Third, supervised UQ methods should be evaluated beyond the task they were trained on, since in-distribution performance can overstate how well they transfer.\looseness=-1\par}

\section*{Limitations}

This paper involved extensive experimentation, training more than 6,000 probes and weighting networks across three base models, eight target datasets, five settings and three seeds, including the analysis of the constraint strength.
In total, the experiments used an estimated 500 to 700 GPU hours, most of them for generating responses and extracting the hidden states, attention and token entropies that the methods use. They also used about 77,000 calls to gpt-5-mini for labelling responses, 32,000 calls to gpt-6.1-terra for locating claim spans and 31,000 calls to Claude Sonnet 5.5 for the second judge.
It may therefore be difficult for others to fully replicate all of our experiments.
Due to these computational requirements, we evaluate three open-weight models between 8B and 14B parameters and do not perform experiments with larger LLMs.
Instead, the model sizes we use are comparable with existing work \citep{chuang-etal-2024-lookback,orgad2025llms,shelmanov-etal-2025-head,vazhentsev-etal-2025-token}.

The settings in \pdl{} order the labelled source data by their similarity to the target, from the target dataset itself to a different task family.
However, each setting can change several factors at once, such as the domain, the response format and length, the difficulty of the task and the definition of quality.
The settings therefore do not isolate a single cause of transfer or degradation.
To limit the effect of any one dataset, the main results are averaged across eight targets and reported for all three models.
In \sODT{}, the single different-task dataset is fixed for each task family, so results in this setting also depend on that choice.
ExpertQA and FActScore have fewer training examples than our budget of 1,800, so differences between settings on these two targets may partly reflect the amount of training data.
To keep the comparison between methods fair, every method is trained on exactly the same responses in each setting.

Finally, we focus on a representative range of single-generation, response-level UQ methods that use token probabilities or the model's internal representations.
We do not evaluate sampling-based approaches such as Semantic Entropy \citep{kuhn2023semantic} and SelfCheckGPT \citep{manakul-etal-2023-selfcheckgpt}, which require multiple generations and therefore have a substantially higher inference cost than the single-generation methods studied here.
We also do not evaluate fine-grained approaches that estimate uncertainty for individual sentences, claims or entities rather than the complete response \citep{zhang-etal-2024-luq,fan-etal-2026-iuq,frost2026stepwise}.
These methods address a different prediction granularity and would require corresponding claim- or sentence-level quality targets rather than the response-level evaluation used by \pdl{}.

\bibliography{custom}

\clearpage
\appendix
\renewcommand{\topfraction}{0.95}
\renewcommand{\dbltopfraction}{0.95}
\renewcommand{\bottomfraction}{0.8}
\renewcommand{\textfraction}{0.05}
\renewcommand{\floatpagefraction}{0.75}
\renewcommand{\dblfloatpagefraction}{0.86}
\setcounter{topnumber}{4}
\setcounter{dbltopnumber}{4}
\setcounter{bottomnumber}{2}
\setcounter{totalnumber}{8}

\makeatletter
\setlength{\@dblfptop}{0pt}
\setlength{\@dblfpsep}{20pt plus 4pt}
\setlength{\@dblfpbot}{0pt plus 1fil}
\makeatother
\raggedbottom

\makeatletter
\newcommand{\placetable}[1]{\par\noindent{\captionsetup{hypcap=false}\renewenvironment{table*}[1][]{\begin{minipage}{\textwidth}\def\@captype{table}\centering}{\end{minipage}}#1}\par\vspace{\dbltextfloatsep}}
\newcommand{\placerow}[2]{\par\noindent{\captionsetup{hypcap=false}\renewenvironment{table}[1][]{\def\@captype{table}\centering}{}%
  \begin{minipage}[t]{0.485\textwidth}\vspace{0pt}#1\end{minipage}\hfill
  \begin{minipage}[t]{0.485\textwidth}\vspace{0pt}#2\end{minipage}}\par\vspace{\dbltextfloatsep}}
\makeatother

\section{\cawsa{} Details}
\label{app:cawsa-details}
In this section we describe how we train \cawsa{} and how we integrate it into hybrid methods.

\subsection{Training \cawsa{}}
\label{app:cawsa}
For a response of length $G$, let $\mathcal{C}$ be the retained positions, which exclude special tokens, and $n=|\mathcal{C}|$.
The weights and score in Equation~\ref{eq:score} are computed over $\mathcal{C}$, with $h_t$ taken from the fixed middle layer in Table~\ref{tab:hparams}.
In the penalty of Equation~\ref{eq:shrink-main}, excluded positions keep a fixed weight of zero, so they add the constant $(G_i-n_i)/G_i$ and no gradient.
The soft ranks of Equation~\ref{eq:softrank-main} and the loss of Equation~\ref{eq:loss-main} are computed within each minibatch, using the batch size in Table~\ref{tab:hparams}.
Hyperparameters are listed in Table~\ref{tab:hparams}.
The training seed controls the initialisation of $g_\phi$ and the minibatch order, while the training and test sets stay fixed.

\begin{table}[h]
  \centering
  \footnotesize\tablestyle
  \setlength{\tabcolsep}{3pt}
  \begin{tabular}{ll}
    \toprule
    Setting & Value \\
    \midrule
    Hidden-state layer        & Llama 15, Qwen 23, Gemma 20$^{\dagger}$ \\
    Weighting network $g_\phi$ & MLP 256--128--64, ReLU \\
    Weight normalisation      & softmax $\times\, n$ (mean 1) \\
    Excluded tokens           & special tokens \\
    Constraint strength       & $\lambda = 2$ \\
    Objective                 & soft rank, $\tau = 1$ \\
    Optimiser                 & AdamW, lr $10^{-3}$, w.\ decay 0.01 \\
    Batch size / epochs       & 32 / 5, no early stopping \\
    Seeds                     & 1, 2, 3; PRR averaged \\
    Training budget           & $\le$1,800 labelled responses \\
    \bottomrule
  \end{tabular}
  \caption{\cawsa{} hyperparameters. $^{\dagger}$Output of the transformer block with this index, counting blocks from 1, so that index 0 is the embedding output. The index is $\lceil N/2\rceil-1$ for $N = 32$, 48 and 42 blocks. The optimiser's weight decay is the AdamW default.}
  \label{tab:hparams}
\end{table}

\subsection{Hybrid Methods with \cawsa{}}
\label{app:combinations}
Two uncertainty scores can lie on different scales, so we convert each to a rank before averaging, as HUQ \citep{vazhentsev-etal-2023-hybrid,vazhentsev-etal-2025-token} and HBO \citep{stacey2026robust} do.

\paragraph{\cawsa{}-HBO.}
\cawsa{}-HBO replaces sequence NLL with \cawsa{} in HBO (Appendix~\ref{app:baselines}) and leaves the gate unchanged.

\paragraph{\hcawsa{}.}
\hcawsa{} averages \cawsa{} and SAPLMA with equal weight after ranking each test response among held-out source responses, separately for each method, so that every response is scored independently.
This follows HUQ, which ranks each test score among held-out training responses \citep{vazhentsev-etal-2025-token}, and HBO, which ranks the distance that sets its gate in the same way \citep{stacey2026robust}.
As in both, the held-out responses come from the two-part split of the training data used by SATMD \citep{vazhentsev-etal-2025-token}, which fits its density on one part, computes features for the other part to train its regressor, and then refits on all the training data.
Each labelled source pool is split once into two halves, which stay the same for every method, model and seed.
Each method is trained on the first half and applied to the second, which gives a reference distribution of held-out scores.
As in all other results, the scores of the test responses come from the method trained on the full pool.
Each test score is mapped to its percentile among the reference scores, and the two percentiles are averaged with equal weight.
The mapping can take at most $n_{\mathrm{ref}}+1$ distinct values, where $n_{\mathrm{ref}}$ is the number of reference responses. Because many test responses therefore share a value, we compute the PRR of \hcawsa{} by giving each group of tied responses the mean quality of the group, which is the expected PRR over all orders of the tied responses.
Averaged over the OOD settings, \hcawsa{} improves on \cawsa{} on all eight targets, by 0.058 on average, and on SAPLMA on five, by 0.025 (95\% CI $[-0.013, +0.068]$).
SAPLMA + attention pooling combines two hidden-state probes in the same way, which tests whether any second method would improve SAPLMA (Section~\ref{sec:ana-complement}).

\paragraph{Test-Ranked Variant.}
A simpler variant converts the two scores to ranks among the test responses of each target and setting, scaled to $[0,1]$, as HBO does when it combines its two scores.
It equals \cawsa{}-HBO with SAPLMA always receiving weight 0.5, the largest weight that HBO gives it.
This variant needs the full set of test responses, but it spreads both scores evenly over them and raises mean OOD PRR by a further 0.007 (Table~\ref{tab:variants}).
Table~\ref{tab:variants} compares the two versions of \hcawsa{} and of SAPLMA + attention pooling with HBO and \cawsa{}-HBO, which also combine their scores with test ranks.

\begin{table}[t]
  \centering
  \fontsize{7.5}{9}\selectfont\tablestyle
  \setlength{\tabcolsep}{1.6pt}
  \begin{tabular}{lcccccc}
    \toprule
    Method & \sID{} & \twoline{Same-\\Task} & \sLOO{} & \twoline{Diff-\\Task} & \twoline{1D-Diff-\\Task} & \twoline{Mean\\OOD} \\
    \midrule
    \grouprow{7}{Single methods} \\
    \ours \cawsa{} & 0.529 & 0.286 & 0.297 & 0.266 & 0.252 & 0.275 \\
    SAPLMA & 0.598 & 0.315 & 0.351 & 0.309 & 0.256 & 0.308 \\
    \grouprow{7}{Source-calibrated combinations} \\
    \ours \hcawsa{} & 0.594 & 0.346 & 0.366 & 0.327 & 0.294 & 0.333 \\
    SAPLMA + attn.\ pooling & 0.595 & 0.321 & 0.341 & 0.301 & 0.243 & 0.301 \\
    \grouprow{7}{Test-ranked combinations} \\
    \ours \hcawsa{} & \textbf{0.600} & \textbf{0.347} & \textbf{0.373} & \textbf{0.330} & \textbf{0.310} & \textbf{0.340} \\
    SAPLMA + attn.\ pooling & 0.599 & 0.320 & 0.348 & 0.300 & 0.252 & 0.305 \\
    HBO & 0.239 & 0.137 & 0.124 & 0.092 & 0.083 & 0.109 \\
    \ours \cawsa{}-HBO & 0.558 & 0.295 & 0.311 & 0.273 & 0.252 & 0.283 \\
    \bottomrule
  \end{tabular}
  \caption{PRR of methods that combine SAPLMA with a second score, grouped by how the two scores are put on a common scale, with \cawsa{} and SAPLMA alone for reference. Source-calibrated combinations rank each score among held-out source responses, and test-ranked combinations rank it among the test responses, as HBO does. Values are averaged over three base models, eight targets and three seeds. Tinted rows are methods proposed in this paper, and bold marks the best score in each column.}
  \label{tab:variants}
\end{table}

\section{\pdl{} Details}
\label{app:benchmark}
In this section we describe how \pdl{} is built and how we compare methods on it.

\subsection{Datasets and Test Sets}
For each base model, we generate one response per prompt.
All splits are fixed files shared by every model, with no overlap between training and test examples.
PubMedQA, XSum and CNN/DailyMail use the 1,800 training and 2,000 test examples of ProbeDrift.
MedQuAD and SAMSum use its 1,800 training examples, with 2,000 further MedQuAD questions and the public SAMSum test split as test sets.
ASQA uses 1,800 questions from its training split and is tested on its development split.
ExpertQA and FActScore are smaller, so a fixed random 30\% of their examples forms the test set and the rest is used for training.
All methods are evaluated on the same test responses in every setting.
Table~\ref{tab:datasets} gives the counts and the mean and median response lengths for each model.

\begin{table*}[t]
  \centering
  \fontsize{7.5}{9}\selectfont\tablestyle
  \setlength{\tabcolsep}{3.6pt}
  \begin{tabular}{lcccccccccccc}
    \toprule
    & \multicolumn{3}{c}{Labelled responses} & \multicolumn{3}{c}{Test responses} & \multicolumn{3}{c}{Mean words} & \multicolumn{3}{c}{Median words [quartiles]} \\
    \cmidrule(lr){2-4}\cmidrule(lr){5-7}\cmidrule(lr){8-10}\cmidrule(lr){11-13}
    Dataset & Llama & Qwen & Gemma & Llama & Qwen & Gemma & Llama & Qwen & Gemma & Llama & Qwen & Gemma \\
    \midrule
    \grouprow{13}{Question answering} \\
    PubMedQA & 3,800 & 3,800 & 3,800 & 2,000 & 2,000 & 2,000 & 30 & 50 & 20 & 16 [11, 28] & 21 [2, 84] & 10 [2, 25] \\
    MedQuAD & 3,800 & 3,800 & 3,800 & 2,000 & 2,000 & 2,000 & 131 & 110 & 191 & 88 [34, 204] & 77 [33, 155] & 170 [73, 312] \\
    ASQA & 2,748 & 2,748 & 2,748 & 948 & 948 & 948 & 24 & 58 & 61 & 10 [4, 18] & 28 [19, 70] & 47 [24, 85] \\
    \grouprow{13}{Summarisation} \\
    XSum & 3,800 & 3,800 & 3,800 & 2,000 & 2,000 & 2,000 & 33 & 34 & 19 & 25 [19, 37] & 32 [25, 40] & 19 [15, 23] \\
    CNN/DailyMail & 3,800 & 3,800 & 3,800 & 2,000 & 2,000 & 2,000 & 43 & 38 & 24 & 29 [23, 52] & 36 [31, 43] & 23 [18, 28] \\
    SAMSum & 2,617 & 2,617 & 2,617 & 817 & 817 & 817 & 25 & 23 & 18 & 18 [13, 29] & 23 [17, 29] & 14 [11, 21] \\
    \grouprow{13}{Factual writing} \\
    ExpertQA & 2,015 & 2,011 & 2,013 & 604 & 604 & 604 & 257 & 148 & 128 & 212 [127, 325] & 90 [28, 252] & 106 [81, 144] \\
    FActScore & 495 & 496 & 499 & 147 & 149 & 150 & 77 & 57 & 127 & 63 [33, 116] & 38 [29, 54] & 117 [30, 210] \\
    \bottomrule
  \end{tabular}
  \caption{\pdl{} targets per base model. Labelled responses are split into the test set and the in-distribution training pool as described above. For factual writing, 2,016 ExpertQA and 499 FActScore responses are generated per model. Responses in which the judge finds no claims are excluded (Appendix~\ref{app:labels}), so the counts differ by model. Mean words = mean length of the test responses in words, rounded. Median words = median length of the test responses, with the lower and upper quartiles in brackets.}
  \label{tab:datasets}
\end{table*}

\subsection{Training Data per Setting}
Unlike ProbeDrift, we place \sST{} before \sLOO{}, as its training data come only from the target's task family.
Table~\ref{tab:pools} lists the labelled training data used in each setting.

\begin{table*}[t]
  \centering
  \footnotesize\tablestyle
  \setlength{\tabcolsep}{2pt}
  \begin{tabular*}{\textwidth}{@{\extracolsep{\fill}}llllll}
    \toprule
    Target family & \sID{} & \sST{} & \sLOO{} & \sDT{} & \sODT{} \\
    \midrule
    QA & target, 1,800 & 2 other QA, 900 each & 7 others, 257 each & 5 non-QA, 349--363 each & XSum, 1,800 \\
    Summarisation & target, 1,800 & 2 other summ., 900 each & 7 others, 257 each & 5 non-summ., 349--363 each & PubMedQA, 1,800 \\
    Factual & target, all$^{\dagger}$ & other factual, all$^{\dagger}$ & 7 others, 257 each & 6 non-factual, 300 each & PubMedQA, 1,800 \\
    \bottomrule
  \end{tabular*}
  \caption{Training data used in each setting, by the task family of the target dataset, with the number of labelled responses taken from each source dataset (at most 1,800 in total). Datasets with fewer labelled responses contribute all they have, without resampling. $^{\dagger}$ExpertQA has 1,411 training examples and FActScore has 349, and all of them are used.}
  \label{tab:pools}
\end{table*}

\subsection{Models and Generation}
\label{app:models}
We generate responses with greedy decoding from Llama-3.1-8B \citep{grattafiori2024llama3}, Qwen2.5-14B \citep{qwen2025qwen25} and Gemma-2-9B \citep{gemma2024gemma2}, three base models from different families.
\cawsa{} and the single-layer hidden-state baselines read a fixed middle layer of each model, in line with \citeauthor{stacey2026robust}'s \citeyearpar{stacey2026robust} finding that middle layers generalise more reliably than final layers (layer indices in Table~\ref{tab:hparams}), while the cross-layer density baselines use features from several layers (Appendix~\ref{app:baselines}).
Some generations continue past the answer, for example by starting a new question.
We cut these responses at the answer boundary before labelling them, so that each response contains only the answer to its prompt.

\subsection{Response-Quality Labels}
\label{app:labels}
All responses are labelled for quality by an LLM judge, gpt-5-mini \citep[gpt-5-mini-2025-08-07;][]{singh2026gpt5}.
We use an LLM judge because, among the correctness functions compared by \citet{santilli-etal-2025-revisiting}, it is the least affected by response length.
The graded scores are used directly, without thresholding them into correct and incorrect labels.
For question answering and summarisation, we use the judge prompts of \citet{stacey2026robust}.
In particular, for question answering, the judge compares the generated answer with the reference answer and any context required to judge it, while for summarisation, the judge receives the source document, generated summary and reference summary, and scores how well the generated summary matches the reference summary.

In factual writing, many different responses can be correct, and each response is long and makes many claims.
The judge therefore checks each claim against reference evidence rather than comparing the whole response with one answer.
It sorts the substantive claims of a response into supported, contradicted and uncovered, using only the reference, which is the expert answer with its cited evidence for ExpertQA and the Wikipedia article about the entity for FActScore.
It returns the factual precision, the number of supported claims divided by the number of all claims, as in FActScore \citep{min-etal-2023-factscore}.
The few responses in which the judge finds no claims receive no precision and are excluded.
Responses that the judge marks as incoherent, or that a rule-based detector flags as severely degenerate before judging, receive a quality of 0.
The same applies to responses that give no answer, such as a bare number in PubMedQA.
Appendix~\ref{app:full} validates the labels against human preferences and repeats the evaluation with a second judge.

\subsection{Averaging and Comparing PRR}
\label{app:averaging}
For supervised methods, PRR is averaged over three training seeds (1, 2 and 3).
For each model, we then average over the eight target datasets, and finally average the three models with equal weight.
Because every model has the same eight targets, this equals the mean over the 24 model--dataset pairs.

To compare two methods, we compute the difference in PRR for each target dataset, averaged over the three models and, for Mean OOD, over the four OOD settings.
The eight targets are the unit of analysis.
Table~\ref{tab:paired} reports the mean difference, the number of targets on which it is positive and a 95\% paired bootstrap confidence interval that resamples targets, using the same resample for all three models.
We do not apply a significance threshold and report all three quantities instead.

\section{Baselines}
\label{app:baselines}
In this section we describe the baselines in Tables~\ref{tab:probability} and~\ref{tab:hybrids}.

\paragraph{TokenSAR.}
We adapt TokenSAR \citep{duan-etal-2024-shifting} to long responses by measuring relevance per sentence rather than per token.
The relevance of a sentence is one minus the similarity between the response with and without that sentence, measured by the cross-encoder \texttt{stsb-roberta-large}, with the last context block of the prompt (up to 800 characters) prepended.
Negative relevance is set to zero, every token inherits the relevance of its sentence, and the score is the relevance-weighted mean of token NLL.
For a response with a single sentence the relevance is uniform, so TokenSAR reduces to mean token NLL, which is common in summarisation, where the prompts ask for one sentence.

\paragraph{Claim-Span Scores.}
\citet{orgad2025llms} find that information about correctness in hidden states is concentrated in the tokens of the exact answer.
We apply this localisation idea to token probabilities.
For each response, gpt-6.1-terra extracts the claim-bearing terms or spans with a prompt specific to the task family.
The extracted strings are checked against the response and aligned to its generated tokens.
Claim-span mean NLL and claim-span sequence NLL are then the mean and the sum of token NLL over the located tokens, falling back to all tokens when no span is located.
Spans are located for 88--100\% of responses per dataset.

\paragraph{Hidden-State Probes.}
SAPLMA and the attention-pooling probe read the same middle layer as \cawsa{} (Table~\ref{tab:hparams}), at the last prompt token and at every generated token, and are trained with a binary cross-entropy loss that uses the graded quality as a soft target.
SAPLMA averages these hidden states and passes the average to an MLP with hidden layers of 256, 128 and 64 units (Adam, learning rate $10^{-3}$, batch size 32, 5 epochs).
The attention-pooling probe instead weights them with attention from a learned query, followed by a linear head (Adam, learning rate $10^{-3}$, L2 penalty $10^{-2}$, batch size 32, 60 epochs), and its softmax temperature is selected on 20\% of the training responses.

\paragraph{Lookback Lens.}
Our response-level adaptation uses the lookback ratio of \citet{chuang-etal-2024-lookback}, the share of each attention head's attention that falls on the context rather than on previously generated tokens.
The ratios are averaged over the generated tokens, and a logistic model with soft labels and an L2 penalty is trained on the resulting features.

\paragraph{Density Baselines.}
We extend the released implementation of SATMD, SATRMD and their hybrids \citep{vazhentsev-etal-2025-token,stacey2026robust} to \pdl{}, although the original study uses AlignScore labels rather than our graded judge labels.
The HUQ hybrids combine each density score with sequence probability after both have been converted to ranks \citep{vazhentsev-etal-2023-hybrid}, while SATMD-MSP and SATRMD-MSP append the sequence NLL and the mean token entropy of the response to the reduced distance features before the regressor is fit.
The features follow the released cross-layer feature selection, which gives 32, 48 and 42 features for Llama-3.1-8B, Qwen2.5-14B and Gemma-2-9B respectively.

\paragraph{Hybrid Back-Off.}
We extend the released implementation of HBO \citep{stacey2026robust} to \pdl{}.
HBO averages SAPLMA and sequence NLL after converting both scores to ranks among the test responses, and gives SAPLMA less weight as a response moves away from the training data.
This distance is the mean Mahalanobis distance of the middle-layer token hidden states of the response from those of the source tokens.
With $p$ the percentile of this distance among held-out training responses, SAPLMA receives weight $\max(0,\,0.5-p)$ and sequence NLL the remainder.
Under \pdl{} task shift, SAPLMA receives zero weight for most test responses, on average over the three models, between 69\% and 88\% of them in \sST{}, \sLOO{} and \sDT{}, and for every response in \sODT{}, where HBO reduces exactly to sequence NLL.
The gate therefore behaves as designed, and HBO is weak on \pdl{} because sequence NLL is a weak long-form score (Table~\ref{tab:probability}).

\section{Analysis of \cawsa{}}
\label{app:qualitative}
In this section we give the analyses behind Sections~\ref{sec:ana-learn}, \ref{sec:ana-constraint} and~\ref{sec:ana-complement}, showing how far \cawsa{} moves from mean token NLL, how it relates to SAPLMA, how much its results depend on the constraint strength, and what its weights pick out.

\begin{table}[t]
  \centering
  \footnotesize\tablestyle
  \setlength{\tabcolsep}{2pt}
  \begin{tabular}{lcccc}
    \toprule
    & All & \sID{} & \twoline{Same-/mixed-\\task OOD} & \twoline{Different-\\task OOD} \\
    \midrule
    \grouprow{5}{Correction size relative to mean token NLL} \\
    \cawsa{}                    & 0.41 & 0.41 & 0.41 & 0.40 \\
    No constraint ($\lambda=0$)  & 0.69 & 0.76 & 0.68 & 0.64 \\
    \grouprow{5}{Rank correlation with mean token NLL} \\
    \cawsa{}                    & 0.68 & 0.51 & 0.69 & 0.72 \\
    No constraint ($\lambda=0$)  & 0.39 & 0.33 & 0.36 & 0.43 \\
    \grouprow{5}{Rank correlation with SAPLMA} \\
    \cawsa{}                    & 0.53 & 0.75 & 0.53 & 0.42 \\
    Attention pooling           & 0.73 & 0.78 & 0.72 & 0.68 \\
    \bottomrule
  \end{tabular}
  \caption{How far \cawsa{} moves from mean token NLL, and how much its scores agree with SAPLMA. Values are medians over the combinations of model, target and setting in each group (120 in total). The correction size is $|C|/\mu$ in Equation~\ref{eq:decomp}, as the median over test responses, averaged over seeds. Correlations are Spearman correlations across the test responses of each combination, and attention pooling is the attention-pooling probe.}
  \label{tab:correction}
\end{table}
\begin{table*}[t]
  \centering
  \footnotesize\tablestyle
  \setlength{\tabcolsep}{9.5pt}
  \begin{tabular}{lccccccccc}
    \toprule
    & \multicolumn{2}{c}{Llama} & \multicolumn{2}{c}{Qwen} & \multicolumn{2}{c}{Gemma} & \multicolumn{2}{c}{Mean} & \\
    \cmidrule(lr){2-3}\cmidrule(lr){4-5}\cmidrule(lr){6-7}\cmidrule(lr){8-9}
    $\lambda$ & \sID{} & OOD & \sID{} & OOD & \sID{} & OOD & \sID{} & OOD & \twoline{Times\\selected} \\
    \midrule
    $0$ (no constraint) & 0.481 & 0.219 & 0.381 & 0.159 & 0.403 & 0.131 & 0.422 & 0.170 & 1 \\
    $0.5$ & 0.539 & 0.292 & 0.463 & 0.212 & 0.499 & 0.202 & 0.500 & 0.235 & 21 \\
    $1$ & 0.553 & 0.314 & 0.478 & 0.230 & 0.519 & 0.222 & 0.516 & 0.255 & 24 \\
    \ours $2$ (\cawsa{}) & 0.556 & 0.328 & 0.496 & 0.254 & 0.534 & 0.243 & 0.529 & 0.275 & 47 \\
    $5$ & 0.536 & 0.335 & 0.489 & 0.269 & 0.534 & 0.256 & 0.520 & 0.287 & 21 \\
    $10$ & 0.507 & 0.325 & 0.473 & 0.270 & 0.509 & 0.253 & 0.496 & 0.282 & 6 \\
    $\infty$ (uniform) & 0.244 & 0.244 & 0.202 & 0.202 & 0.162 & 0.162 & 0.203 & 0.203 & -- \\
    \midrule
    Selected on source & 0.555 & 0.311 & 0.489 & 0.250 & 0.538 & 0.237 & 0.528 & 0.266 & -- \\
    \bottomrule
  \end{tabular}
  \caption{Sensitivity of \cawsa{} to the constraint strength $\lambda$, as PRR in-distribution and averaged over the four OOD settings, for each base model (averaged over eight targets and three seeds) and the mean over models. The uniform-weights limit ($\lambda\to\infty$) is mean token NLL over the tokens \cawsa{} retains. The last row selects $\lambda$ separately for each model, target and setting from the labelled source data alone, and the last column counts how often each value is selected over these 120 combinations (Appendix~\ref{app:constraint}).}
  \label{tab:lambda}
\end{table*}

\subsection{Correction and Agreement with SAPLMA}
\label{app:agreement}
Table~\ref{tab:correction} measures how far the learned weights move \cawsa{} away from mean token NLL.
The correction $C$ in Equation~\ref{eq:decomp} is the part of the \cawsa{} score that the weights add to mean token NLL.
With the constraint, the correction is about 40\% of mean token NLL, compared with 69\% without it, and the rank correlation between \cawsa{} and mean token NLL rises from 0.39 to 0.68.
The constraint reduces the correction in 118 of the 120 combinations of model, target and setting and increases this correlation in all 120.
Under different-task OOD, the correction is smallest and the correlation with mean token NLL is highest, so \cawsa{} stays closest to its anchor when the training data come from another task.

At the level of response scores, \cawsa{} agrees with SAPLMA less than the attention-pooling probe does, in 113 of the 120 combinations, and the gap widens as the training data move away from the target.
\cawsa{} therefore ranks responses differently from SAPLMA, which is consistent with combining the two improving on SAPLMA out of distribution (Section~\ref{sec:ana-complement}).

\subsection{Constraint Strength}
\label{app:constraint}
In this section we show that our conclusions do not depend on the exact constraint strength.
All main results use $\lambda=2$, which we set early in development in a pilot on PubMedQA.
Table~\ref{tab:lambda} reports two checks of this choice.
First, to test whether another value would change our conclusions, we train \cawsa{} with every $\lambda$ in $\{0, 0.5, 1, 2, 5, 10\}$ for every model, target and setting (the rows of Table~\ref{tab:lambda}).
Averaged over models, $\lambda=2$ gives the highest in-distribution PRR and is within 0.012 of the highest OOD PRR, reached at $\lambda=5$, and every value between 1 and 10 is within 0.04 of it.
Removing the constraint ($\lambda=0$), by contrast, lowers OOD PRR by about 0.11.

Second, because PubMedQA is also an evaluation target, we select $\lambda$ without any target data (the last row and the last column of Table~\ref{tab:lambda}).
For each model, target and setting, every candidate value is trained on one half of the labelled source pool and scored on the other half, using the split of \hcawsa{} (Appendix~\ref{app:combinations}).
The value with the highest held-out PRR, averaged over seeds, is selected, with ties going to the smaller value, and is then trained on the full pool and applied to the target.
This selection chooses $\lambda=0$ only once, chooses $\lambda=2$ most often, and gives almost the same PRR as $\lambda=2$, with mean differences of $-0.009$ out of distribution (95\% CI $[-0.016, -0.002]$) and $-0.001$ in-distribution ($[-0.008, +0.006]$).
Our conclusions therefore depend on constraining the weights more than on the exact strength.

\subsection{What the Weights Pick Out}
\label{app:weights}
\label{app:examples}
In this section we show that \cawsa{} weights follow neither token surprisal nor the tokens that state claims.
The \cawsa{} weights are clearly non-uniform, with a median normalised entropy of 0.78 (1 for uniform weights, 0 for all weight on one token), but only weakly related to token surprisal, with a median within-response Spearman correlation of 0.26 between the weight and the surprisal of a token.
They also do not consistently favour the tokens that carry claims.
On Llama-3.1-8B, the share of weight on the claim-bearing tokens located for the claim-span scores (Appendix~\ref{app:baselines}), divided by their share of tokens, has a median of 0.97 across the 40 combinations of target and setting, close to the value of one for uniform weights.

The examples in Figures~\ref{fig:cawsa} and~\ref{fig:examples} illustrate these points.
In the FActScore biography of Figure~\ref{fig:cawsa}, the largest \cawsa{} weights fall on \textit{lawyer} and \textit{ballet}, later in the response, whereas the surprising token \textit{actress} receives little \cawsa{} weight.
In the ASQA response (a) of Figure~\ref{fig:examples}, the most surprising token, \textit{The}, receives less than half the weight of the wrong name.
In the XSum summary (b), the most surprising token is the linking word \textit{which}, which receives almost no weight.
In the ExpertQA response (c), the most surprising token is the linking word \textit{as}, which carries no content.

In other words, \cawsa{} does not simply up-weight surprising tokens, or the tokens that a reader would consider important.
If what makes the surprisal of a token informative depends more on how the token is used than on the task, the learned weights may carry over to other tasks, which would be consistent with \cawsa{} keeping its advantage over the fixed rules under different-task OOD (Table~\ref{tab:probability}).

\section{Additional Results}
\label{app:full}
In this section we give the full results behind Section~\ref{sec:probability}, and show how consistent they are across target datasets, base models, training seeds, evaluation metrics, judges and response lengths.

\paragraph{Paired Comparisons.}
Table~\ref{tab:paired} shows how consistent the main comparisons are across the eight targets, setting by setting.
\cawsa{} improves on mean token NLL, on minimum token probability and on its unconstrained version in every setting, each time on at least five of the eight targets.
SAPLMA leads \cawsa{} by 0.070 in-distribution, but this lead shrinks to 0.044 in \sDT{} and almost disappears in the most distant shift (0.004 under \sODT{}), where each method is better on four targets.
Adding \cawsa{} to SAPLMA, which gives \hcawsa{}, improves it on five of the eight targets in every OOD setting, whereas adding attention pooling leaves Mean OOD PRR almost unchanged.

\paragraph{Additional Base Model.}
As an additional check, Table~\ref{tab:qwen-avg} repeats the evaluation of Table~\ref{tab:hybrids} on a third base model, Qwen2.5-14B, and gives the average over the three base models.
The conclusions are unchanged.
As on the other two models, \hcawsa{} has the highest Mean OOD PRR on Qwen2.5-14B, and \cawsa{} stays above every training-free method in every setting except \sDT{} (Table~\ref{tab:probability}).

\paragraph{Results per Target.}
Table~\ref{tab:per-dataset} gives the per-target results behind Section~\ref{sec:res-hybrid} for \cawsa{}, SAPLMA and \hcawsa{}.
Under different-task OOD, \hcawsa{} improves on SAPLMA on five of the eight targets and in two of the three task families.
The improvement is largest for factual writing, where \cawsa{} also outperforms SAPLMA. The exceptions are CNN/DailyMail, where the two differ by 0.007, and PubMedQA and XSum, where \cawsa{} is far below SAPLMA.

\paragraph{Fixed Rules per Model and Target.}
Table~\ref{tab:fixed-rules} gives the values behind Figure~\ref{fig:fixed-rules} and Table~\ref{tab:probability}.
No fixed rule is best for every model and target, whereas in-distribution \cawsa{} is above both mean token NLL and minimum token probability on all 24 model--target pairs.

\paragraph{Variation across Training Seeds.}
Table~\ref{tab:seed-sd} shows that our results are stable across training seeds.
The averages we report have a standard deviation across seeds of at most 0.007 for \cawsa{} and at most 0.010 for any of the three methods, well below the drop from in-distribution to OOD PRR and below the main Mean OOD differences between methods (Table~\ref{tab:paired}).
A single model and target varies more, especially when the training data come from other tasks, which is why we average over seeds, targets and models.

\paragraph{AUROC.}
To check that our conclusions do not depend on PRR, Table~\ref{tab:auroc} also reports AUROC, treating responses with a quality label below 0.5 as incorrect, so that 0.5 is random ranking and 1 is perfect separation.
As with PRR, \cawsa{} improves on all three fixed rules in every setting.
\hcawsa{} has the highest AUROC in every OOD setting except \sLOO{} and on Mean OOD, whereas SAPLMA + attention pooling does not improve on SAPLMA on Mean OOD.

\paragraph{Second Judge.}
To test whether our findings depend on the judge, we relabel all test responses with a judge from a different model family (Claude Sonnet 5.5).
We then recompute PRR for the main methods without retraining (Table~\ref{tab:judge}).
The ordering of the supervised methods remains the same under both judges, with \hcawsa{} improving on SAPLMA under each judge.
The benefit of the learned weights also holds, with \cawsa{} improving on mean token NLL by a similar margin under each judge (0.070 and 0.084).

\paragraph{Human Validation.}
To test how well the judge labels agree with human judgements, we validate them against human preferences, following the protocol of \citet{stacey2026robust}.
One author compared pairs of test responses and picked which was better, blind to all labels and scores.
We used one dataset per task family (XSum, ASQA and FActScore, with Llama-3.1-8B) and collected at least 50 preferences per dataset from randomly drawn pairs.
Table~\ref{tab:human} gives Somers' $D$ between each judge and the human preferences.
Both judges agree closely with the human preferences.

We then reassess the main methods against the human preferences on the same 153 pairs.
The supervised methods (\cawsa{}, SAPLMA and \hcawsa{}) agree more closely with the human preferences than the training-free scores, both in-distribution and on Mean OOD.

\paragraph{Response Length.}
\cawsa{} addresses the aggregation of token probabilities, which becomes more challenging as responses get longer.
To test how performance varies with response length, we split the test responses of each dataset into three equal groups by length (Table~\ref{tab:length}).
\cawsa{} improves on mean token NLL in all three groups (by 0.056, 0.049 and 0.129).
The improvement is largest for the longest responses, where its 95\% CI excludes zero.
Under different-task OOD, the improvement is also largest for the longest responses (0.029, 0.039 and 0.127).
These results show the benefit of the learned weights for long-form generation.

\paragraph{Token Entropy.}
\cawsa{} can also be applied to token entropy in place of surprisal.
We use surprisal in our main experiments because the standard fixed rules (sequence NLL, mean token NLL and minimum token probability) are defined on it.
To test whether activation-weighted aggregation works similarly well with entropy, we train \cawsa{} on token entropy, with everything else unchanged (Table~\ref{tab:entropy}).
The two versions perform similarly, with an average difference in Mean OOD PRR of $+0.011$ (95\% CI $[-0.011, +0.034]$).
The learned weighting also adds value with entropy, with \cawsa{} improving on mean token entropy by 0.082 on Mean OOD (95\% CI $[+0.023, +0.137]$).
Therefore, activation-weighted aggregation is not tied to surprisal.

\section{AI Usage}
\label{app:ai}
Claude and ChatGPT were used to provide feedback on the writing in this paper, and Claude Code was used to review code and help refactor the released repository. The research questions, method, experiments and conclusions are the authors' own, and the authors checked all text, code and results.

\onecolumn
\ifdefined\nolinenumbers\nolinenumbers\fi
\placetable{\begin{table*}[t]
  \centering
  \footnotesize\tablestyle
  \setlength{\tabcolsep}{1.9pt}
  \begin{tabular*}{\textwidth}{@{\extracolsep{\fill}}lccccccc}
    \toprule
    Comparison & \sID{} & \twoline{Same-\\Task} & \sLOO{} & \twoline{Diff-\\Task} & \twoline{1D-Diff-\\Task} & \twoline{Mean\\OOD} & \twoline{95\% CI,\\Mean OOD} \\
    \midrule
    \grouprow{8}{\cawsa{} compared with} \\
    Mean token NLL & $+$0.323 (8) & $+$0.081 (7) & $+$0.092 (7) & $+$0.060 (6) & $+$0.047 (5) & $+$0.070 (7) & [$+$0.017, $+$0.119] \\
    Minimum token probability & $+$0.336 (8) & $+$0.094 (6) & $+$0.105 (7) & $+$0.073 (6) & $+$0.060 (5) & $+$0.083 (6) & [$+$0.015, $+$0.150] \\
    Unconstrained \cawsa{} ($\lambda=0$) & $+$0.107 (8) & $+$0.114 (8) & $+$0.118 (7) & $+$0.106 (7) & $+$0.083 (8) & $+$0.105 (8) & [$+$0.064, $+$0.155] \\
    SAPLMA & $-$0.070 (0) & $-$0.029 (2) & $-$0.054 (3) & $-$0.044 (2) & $-$0.004 (4) & $-$0.033 (3) & [$-$0.091, $+$0.023] \\
    \grouprow{8}{SAPLMA combined with a second method, compared with SAPLMA alone} \\
    With \cawsa{} (\hcawsa{}) & $-$0.004 (3) & $+$0.030 (5) & $+$0.015 (5) & $+$0.017 (5) & $+$0.038 (5) & $+$0.025 (5) & [$-$0.013, $+$0.068] \\
    With attention pooling & $-$0.003 (4) & $+$0.006 (4) & $-$0.009 (2) & $-$0.009 (4) & $-$0.013 (4) & $-$0.006 (2) & [$-$0.017, $+$0.005] \\
    \grouprow{8}{\hcawsa{} compared with} \\
    SAPLMA + attention pooling & 0.000 (5) & $+$0.025 (4) & $+$0.024 (5) & $+$0.026 (6) & $+$0.051 (3) & $+$0.031 (5) & [$-$0.010, $+$0.078] \\
    HBO & $+$0.355 (8) & $+$0.209 (7) & $+$0.242 (8) & $+$0.235 (8) & $+$0.211 (6) & $+$0.224 (7) & [$+$0.130, $+$0.310] \\
    \bottomrule
  \end{tabular*}
  \caption{Paired comparisons behind Section~\ref{sec:probability}. Each cell gives the difference in PRR between the first and the second method, averaged over the eight targets and the three base models, and in brackets the number of targets (out of eight) on which the first method is better. The first method is the one named in the group heading, except in the middle group, where it is SAPLMA combined with the method in the row. The last column gives a 95\% paired bootstrap confidence interval over targets for the Mean OOD difference (Appendix~\ref{app:averaging}). Combinations are source-calibrated.}
  \label{tab:paired}
\end{table*}
}
\placetable{\begin{table*}[t]
  \centering
  \scriptsize\tablestyle
  \setlength{\tabcolsep}{2.2pt}
  \begin{tabular}{lcccccccccccc}
    \toprule
    & \multicolumn{6}{c}{Qwen2.5-14B} & \multicolumn{6}{c}{Average over three models} \\
    \cmidrule(lr){2-7}\cmidrule(lr){8-13}
    Method & \sID{} & \sST{} & \sLOO{} & \sDT{} & \sODT{} & \twoline{Mean\\OOD} & \sID{} & \sST{} & \sLOO{} & \sDT{} & \sODT{} & \twoline{Mean\\OOD} \\
    \midrule
    \grouprow{13}{Learned probability aggregation (ours)} \\
    \ours \cawsa{} & 0.496 & 0.250 & 0.264 & 0.236 & 0.267 & 0.254 & 0.529 & 0.286 & 0.297 & 0.266 & 0.252 & 0.275 \\
    \grouprow{13}{Hidden-state probes} \\
    Attention pooling & 0.503 & 0.226 & 0.247 & 0.263 & 0.203 & 0.235 & 0.554 & 0.275 & 0.295 & 0.254 & 0.208 & 0.258 \\
    Lookback Lens & 0.570 & 0.186 & \textbf{0.355} & \textbf{0.392} & 0.287 & 0.305 & 0.552 & 0.212 & 0.283 & 0.250 & 0.148 & 0.223 \\
    SAPLMA & \textbf{0.576} & 0.238 & 0.318 & 0.326 & 0.258 & 0.285 & \textbf{0.598} & 0.315 & 0.351 & 0.309 & 0.256 & 0.308 \\
    \grouprow{13}{Cross-layer density} \\
    SATMD & 0.300 & $-$0.017 & 0.019 & 0.065 & $-$0.057 & 0.003 & 0.326 & 0.013 & 0.020 & 0.073 & 0.002 & 0.027 \\
    SATRMD & 0.276 & 0.040 & 0.173 & 0.182 & 0.002 & 0.099 & 0.301 & 0.028 & 0.101 & 0.086 & $-$0.008 & 0.052 \\
    \grouprow{13}{Existing hybrid methods} \\
    HUQ-SATMD & 0.317 & 0.047 & $-$0.003 & 0.049 & $-$0.057 & 0.009 & 0.343 & 0.065 & 0.029 & 0.070 & 0.015 & 0.045 \\
    HUQ-SATRMD & 0.325 & 0.073 & 0.167 & 0.165 & 0.002 & 0.102 & 0.330 & 0.102 & 0.111 & 0.081 & 0.016 & 0.078 \\
    SATMD-MSP & 0.387 & 0.174 & 0.125 & 0.183 & $-$0.007 & 0.119 & 0.400 & 0.161 & 0.127 & 0.185 & 0.002 & 0.119 \\
    SATRMD-MSP & 0.410 & 0.172 & 0.236 & 0.251 & 0.001 & 0.165 & 0.408 & 0.154 & 0.219 & 0.193 & $-$0.005 & 0.140 \\
    HBO & 0.156 & 0.098 & 0.051 & $-$0.002 & $-$0.028 & 0.030 & 0.239 & 0.137 & 0.124 & 0.092 & 0.083 & 0.109 \\
    \grouprow{13}{Hybrid methods with \cawsa{} (ours)} \\
    \ours \cawsa{}-HBO & 0.527 & 0.269 & 0.290 & 0.259 & 0.267 & 0.271 & 0.558 & 0.295 & 0.311 & 0.273 & 0.252 & 0.283 \\
    \ours \hcawsa{} & 0.572 & \textbf{0.293} & 0.326 & 0.322 & \textbf{0.292} & \textbf{0.308} & 0.594 & \textbf{0.346} & \textbf{0.366} & \textbf{0.327} & \textbf{0.294} & \textbf{0.333} \\
    \bottomrule
  \end{tabular}
  \caption{PRR on Qwen2.5-14B, an additional base model, and averaged over the three base models with equal weight, each averaged over the eight targets and, for seeded methods, three seeds. The methods are those of Table~\ref{tab:hybrids}. Mean OOD = mean of the four OOD settings. Tinted rows are methods proposed in this paper. Bold marks the best score in each column.}
  \label{tab:qwen-avg}
\end{table*}
}
\placetable{\begin{table*}[t]
  \centering
  \footnotesize\tablestyle
  \setlength{\tabcolsep}{2.8pt}
  \begin{tabular}{l>{\columncolor{oursbg}}cc>{\columncolor{oursbg}}c>{\columncolor{oursbg}}cc>{\columncolor{oursbg}}c>{\columncolor{oursbg}}cc>{\columncolor{oursbg}}c}
    \toprule
    & \multicolumn{3}{c}{ID} & \multicolumn{3}{c}{Same-/mixed-task OOD} & \multicolumn{3}{c}{Different-task OOD} \\
    \cmidrule(lr){2-4}\cmidrule(lr){5-7}\cmidrule(lr){8-10}
    Dataset & \cawsa{} & SAPLMA & \twoline{Hybrid\\\cawsa{}} & \cawsa{} & SAPLMA & \twoline{Hybrid\\\cawsa{}} & \cawsa{} & SAPLMA & \twoline{Hybrid\\\cawsa{}} \\
    \midrule
    \grouprow{10}{Question answering} \\
    PubMedQA & 0.629 & \textbf{0.781} & 0.751 & 0.232 & \textbf{0.438} & 0.387 & 0.244 & \textbf{0.362} & 0.326 \\
    MedQuAD & 0.574 & 0.599 & \textbf{0.614} & 0.225 & 0.300 & \textbf{0.306} & 0.250 & 0.244 & \textbf{0.285} \\
    ASQA & 0.507 & 0.521 & \textbf{0.554} & 0.393 & 0.377 & \textbf{0.445} & 0.332 & 0.293 & \textbf{0.359} \\
    \textit{Family mean} & 0.570 & 0.634 & \textbf{0.640} & 0.283 & 0.372 & \textbf{0.379} & 0.275 & 0.299 & \textbf{0.323} \\
    \grouprow{10}{Summarisation} \\
    XSum & 0.391 & \textbf{0.509} & 0.497 & 0.139 & \textbf{0.247} & 0.210 & 0.043 & \textbf{0.215} & 0.151 \\
    CNN/DM & 0.417 & \textbf{0.490} & 0.465 & 0.263 & 0.305 & \textbf{0.334} & 0.140 & \textbf{0.189} & 0.182 \\
    SAMSum & 0.584 & \textbf{0.665} & 0.661 & 0.329 & 0.270 & \textbf{0.331} & 0.333 & 0.351 & \textbf{0.386} \\
    \textit{Family mean} & 0.464 & \textbf{0.555} & 0.541 & 0.244 & 0.274 & \textbf{0.292} & 0.172 & \textbf{0.252} & 0.239 \\
    \grouprow{10}{Factual writing} \\
    ExpertQA & 0.380 & 0.427 & \textbf{0.430} & 0.119 & \textbf{0.169} & 0.162 & 0.137 & 0.154 & \textbf{0.159} \\
    FActScore & 0.746 & \textbf{0.793} & 0.781 & 0.632 & 0.557 & \textbf{0.669} & 0.592 & 0.453 & \textbf{0.633} \\
    \textit{Family mean} & 0.563 & \textbf{0.610} & 0.606 & 0.375 & 0.363 & \textbf{0.416} & 0.364 & 0.303 & \textbf{0.396} \\
    \midrule
    Mean over all targets & 0.529 & \textbf{0.598} & 0.594 & 0.291 & 0.333 & \textbf{0.356} & 0.259 & 0.283 & \textbf{0.310} \\
    \bottomrule
  \end{tabular}
  \caption{PRR for each target dataset of \cawsa{}, SAPLMA (the strongest baseline on average, Section~\ref{sec:res-probes}) and their combination, \hcawsa{}, averaged over the three base models and three seeds. Same-/mixed-task OOD averages the \sST{} and \sLOO{} settings, and different-task OOD averages the \sDT{} and \sODT{} settings. Family means average the targets of each task family. Tinted columns are methods proposed in this paper. Bold marks the best of the three methods in each group.}
  \label{tab:per-dataset}
\end{table*}
}
\placetable{\begin{table*}[t]
  \centering
  \footnotesize\tablestyle
  \setlength{\tabcolsep}{2.6pt}
  \begin{tabular}{lccc>{\columncolor{oursbg}}cccc>{\columncolor{oursbg}}cccc>{\columncolor{oursbg}}c}
    \toprule
    & \multicolumn{4}{c}{Llama-3.1-8B} & \multicolumn{4}{c}{Qwen2.5-14B} & \multicolumn{4}{c}{Gemma-2-9B} \\
    \cmidrule(lr){2-5}\cmidrule(lr){6-9}\cmidrule(lr){10-13}
    Dataset & Seq & Mean & Min & \cawsa{} & Seq & Mean & Min & \cawsa{} & Seq & Mean & Min & \cawsa{} \\
    \midrule
    \grouprow{13}{Question answering} \\
    PubMedQA & 0.272 & 0.050 & 0.191 & 0.693 & $-$0.880 & 0.312 & $-$0.236 & 0.658 & 0.370 & $-$0.164 & 0.408 & 0.537 \\
    MedQuAD & $-$0.097 & 0.189 & 0.032 & 0.558 & $-$0.143 & 0.297 & 0.039 & 0.543 & $-$0.020 & 0.177 & $-$0.087 & 0.620 \\
    ASQA & 0.373 & 0.352 & 0.398 & 0.552 & 0.205 & 0.234 & 0.210 & 0.445 & 0.317 & 0.289 & 0.300 & 0.525 \\
    \grouprow{13}{Summarisation} \\
    XSum & $-$0.196 & 0.032 & 0.062 & 0.426 & $-$0.072 & 0.033 & 0.163 & 0.388 & $-$0.227 & $-$0.209 & $-$0.044 & 0.360 \\
    CNN/DM & $-$0.098 & 0.411 & 0.107 & 0.577 & $-$0.294 & $-$0.110 & $-$0.102 & 0.315 & 0.010 & 0.151 & 0.115 & 0.359 \\
    SAMSum & 0.076 & 0.492 & 0.221 & 0.618 & 0.306 & 0.326 & 0.219 & 0.530 & 0.097 & 0.416 & 0.109 & 0.603 \\
    \grouprow{13}{Factual writing} \\
    ExpertQA & 0.083 & $-$0.037 & 0.211 & 0.402 & 0.164 & $-$0.120 & 0.199 & 0.310 & 0.294 & 0.158 & 0.229 & 0.426 \\
    FActScore & 0.334 & 0.462 & 0.536 & 0.620 & 0.486 & 0.668 & 0.678 & 0.777 & 0.622 & 0.513 & 0.655 & 0.841 \\
    \bottomrule
  \end{tabular}
  \caption{PRR of the three fixed aggregation rules and of \cawsa{} in-distribution for each base model and target dataset, the values behind Figure~\ref{fig:fixed-rules} and, averaged over targets, Table~\ref{tab:probability} (Seq = sequence NLL; Mean = mean token NLL; Min = minimum token probability). Fixed rules use no labelled data, so the same values apply to every setting. \cawsa{} values are averaged over three seeds, and Table~\ref{tab:per-dataset} gives its OOD results per target. Tinted columns are the method proposed in this paper.}
  \label{tab:fixed-rules}
\end{table*}
}
\placerow{\begin{table}[t]
  \centering
  \fontsize{7.5}{9}\selectfont\tablestyle
  \setlength{\tabcolsep}{1.9pt}
  \begin{tabular}{lcccccc}
    \toprule
    Method & \sID{} & \twoline{Same-\\Task} & \sLOO{} & \twoline{Diff-\\Task} & \twoline{1D-Diff-\\Task} & \twoline{Mean\\OOD} \\
    \midrule
    \grouprow{7}{SD of the reported average (24 pairs)} \\
    \ours \cawsa{} & 0.005 & 0.007 & 0.003 & 0.006 & 0.007 & 0.003 \\
    SAPLMA & 0.003 & 0.003 & 0.010 & 0.010 & 0.001 & 0.006 \\
    \ours \hcawsa{} & 0.006 & 0.002 & 0.004 & 0.008 & 0.005 & 0.004 \\
    \grouprow{7}{Mean SD of one model--target pair} \\
    \ours \cawsa{} & 0.016 & 0.029 & 0.033 & 0.028 & 0.024 & 0.013 \\
    SAPLMA & 0.012 & 0.021 & 0.025 & 0.024 & 0.031 & 0.014 \\
    \ours \hcawsa{} & 0.015 & 0.020 & 0.022 & 0.018 & 0.026 & 0.011 \\
    \bottomrule
  \end{tabular}
  \caption{Standard deviation of PRR across the three training seeds. The upper block gives the standard deviation of the averages we report, computed over eight targets and three base models for each seed. The lower block gives the standard deviation for a single model and target, averaged over the 24 model--target pairs. Mean OOD is the mean of the four OOD settings, computed for each seed. Tinted rows are methods proposed in this paper.}
  \label{tab:seed-sd}
\end{table}
}
  {\begin{table}[t]
  \centering
  \fontsize{7.5}{9}\selectfont\tablestyle
  \setlength{\tabcolsep}{1.6pt}
  \begin{tabular}{lcccccc}
    \toprule
    Method & \sID{} & \twoline{Same-\\Task} & \sLOO{} & \twoline{Diff-\\Task} & \twoline{1D-Diff-\\Task} & \twoline{Mean\\OOD} \\
    \midrule
    Sequence NLL & 0.555 & 0.555 & 0.555 & 0.555 & 0.555 & 0.555 \\
    Mean token NLL & 0.599 & 0.599 & 0.599 & 0.599 & 0.599 & 0.599 \\
    Min.\ token prob. & 0.610 & 0.610 & 0.610 & 0.610 & 0.610 & 0.610 \\
    \midrule
    \ours \cawsa{} & 0.766 & 0.650 & 0.653 & 0.635 & 0.617 & 0.639 \\
    SAPLMA & \textbf{0.805} & 0.682 & \textbf{0.696} & 0.668 & 0.637 & 0.671 \\
    \midrule
    SAPLMA + attn.\ pooling & \textbf{0.805} & 0.678 & 0.689 & 0.663 & 0.628 & 0.665 \\
    \ours \hcawsa{} & 0.803 & \textbf{0.686} & 0.693 & \textbf{0.672} & \textbf{0.641} & \textbf{0.673} \\
    \bottomrule
  \end{tabular}
  \caption{AUROC, treating responses with a quality label below 0.5 as incorrect, averaged over seeds, eight targets and three base models. Combinations are source-calibrated. Tinted rows are methods proposed in this paper, and bold marks the best score in each column.}
  \label{tab:auroc}
\end{table}
}
\placerow{\begin{table}[t]
  \centering
  \fontsize{7.5}{9}\selectfont\tablestyle
  \setlength{\tabcolsep}{6pt}
  \begin{tabular}{lcc}
    \toprule
    Method & gpt-5-mini & Claude Sonnet 5.5 \\
    \midrule
    Mean token NLL & 0.205 & 0.199 \\
    Min.\ token prob. & 0.192 & 0.229 \\
    \ours \cawsa{} & 0.275 & 0.283 \\
    SAPLMA & 0.308 & 0.295 \\
    \ours \hcawsa{} & \textbf{0.333} & \textbf{0.335} \\
    \bottomrule
  \end{tabular}
  \caption{Mean OOD PRR with the labels of our judge and of a second judge from a different model family, averaged over eight targets, three base models and, for trained methods, three seeds. No method is retrained. \hcawsa{} improves on SAPLMA by 0.025 (95\% CI $[-0.013, +0.068]$) and by 0.040 ($[-0.004, +0.085]$). \hcawsa{} is source-calibrated. Tinted rows are methods proposed in this paper, and bold marks the best score in each column.}
  \label{tab:judge}
\end{table}
}
  {\begin{table}[t]
  \centering
  \fontsize{7.5}{9}\selectfont\tablestyle
  \setlength{\tabcolsep}{6pt}
  \begin{tabular}{lccc}
    \toprule
    Method & \twoline{Shortest\\third} & \twoline{Middle\\third} & \twoline{Longest\\third} \\
    \midrule
    Mean token NLL & 0.152 & 0.208 & 0.156 \\
    Min.\ token prob. & 0.139 & 0.198 & 0.219 \\
    \ours \cawsa{} & 0.208 & 0.258 & 0.285 \\
    SAPLMA & \textbf{0.285} & 0.290 & 0.297 \\
    \ours \hcawsa{} & 0.274 & \textbf{0.314} & \textbf{0.337} \\
    \midrule
    Median words & 22 & 55 & 128 \\
    \bottomrule
  \end{tabular}
  \caption{Mean OOD PRR by response length, averaged over eight targets, three base models and, for trained methods, three seeds. The test responses of each model and target are split into three equal groups by their number of words. Median words is the median length of each group, averaged over the 24 model--target pairs. PRR is computed within each group, so it is comparable across methods but not across groups. \hcawsa{} is source-calibrated. Tinted rows are methods proposed in this paper, and bold marks the best score in each column.}
  \label{tab:length}
\end{table}
}
\placerow{\begin{table}[t]
  \centering
  \fontsize{7.5}{9}\selectfont\tablestyle
  \setlength{\tabcolsep}{6pt}
  \begin{tabular}{lcccc}
    \toprule
    Setting & Llama & Qwen & Gemma & Average \\
    \midrule
    \sID{} & $-$0.008 & $+$0.001 & $-$0.006 & $-$0.004 \\
    \sDT{} & $+$0.031 & $+$0.004 & $+$0.041 & $+$0.025 \\
    Mean OOD & $+$0.007 & $+$0.003 & $+$0.024 & $+$0.011 \\
    \bottomrule
  \end{tabular}
  \caption{Difference in PRR between \cawsa{} applied to token entropy and \cawsa{} applied to token surprisal, averaged over eight targets and three seeds. Positive values favour entropy.}
  \label{tab:entropy}
\end{table}
}
  {\begin{table}[t]
  \centering
  \fontsize{7.5}{9}\selectfont\tablestyle
  \setlength{\tabcolsep}{2.45pt}
  \begin{tabular}{lcccc}
    \toprule
    Judge & XSum & ASQA & FActScore & Pooled [95\% CI] \\
    \midrule
    gpt-5-mini & 0.800 & 0.900 & 0.925 & 0.876 [0.804, 0.941] \\
    Claude Sonnet 5.5 & 0.840 & 0.960 & 0.868 & 0.889 [0.830, 0.941] \\
    Pairs (excluded) & 50 (35) & 50 (31) & 53 (55) & 153 (121) \\
    \midrule
    Method & \multicolumn{3}{c}{\sID{} [95\% CI]} & Mean OOD [95\% CI] \\
    \midrule
    Mean token NLL & \multicolumn{3}{c}{0.163 [0.020, 0.307]} & 0.163 [0.020, 0.307] \\
    Min.\ token prob. & \multicolumn{3}{c}{0.346 [0.190, 0.490]} & 0.346 [0.190, 0.490] \\
    \ours \cawsa{} & \multicolumn{3}{c}{0.590 [0.473, 0.704]} & 0.382 [0.279, 0.486] \\
    SAPLMA & \multicolumn{3}{c}{\textbf{0.630} [0.521, 0.730]} & 0.401 [0.305, 0.491] \\
    \ours \hcawsa{} & \multicolumn{3}{c}{0.612 [0.495, 0.721]} & \textbf{0.522} [0.429, 0.613] \\
    \bottomrule
  \end{tabular}
  \caption{Somers' $D$ with human preferences on pairs of Llama-3.1-8B test responses (1 = full agreement, 0 = none). Pairs with no preference are excluded. The lower block compares methods on the same 153 pairs, averaged over three seeds for trained methods. Tinted rows are methods proposed in this paper, and bold marks the best method in each column.}
  \label{tab:human}
\end{table}
}

\end{document}